\documentclass[12pt,authoryear]{article}
\newcommand{\blind}{1}
\usepackage{amssymb,amsthm}
\usepackage{amsmath}
\usepackage{natbib}
\usepackage{bibunits}
\usepackage{array}
\usepackage{graphicx}
\newcolumntype{C}[1]{>{\centering\arraybackslash}p{#1}}
\defaultbibliographystyle{plainnat}  % 或elsarticle-harv
\defaultbibliography{bibfile_main} % 默认文献库

\usepackage{graphicx,enumitem,subcaption,physics}
\usepackage{tikz}
\usetikzlibrary{calc}
\usetikzlibrary{positioning} 
\usetikzlibrary{arrows.meta}
\usetikzlibrary{shadows}
\usepackage{algorithm}   
\usepackage{algpseudocode} 
\usepackage[table]{xcolor}

\usepackage{booktabs}
\usepackage{multirow}
\usepackage{setspace}
\newtheorem{theorem}{Theorem}[section]

\newtheorem{assumption}{Assumption}[section]

\newtheorem{lemma}{Lemma}[section]
\newtheorem{corollary}{Corollary}[section]

\usepackage{chngcntr}
\counterwithin{table}{section}
\counterwithin{algorithm}{section}
\counterwithin{figure}{section}
\numberwithin{equation}{section}
\usepackage[colorlinks=true, linkcolor=blue, urlcolor=black, citecolor=blue]{hyperref}
\usepackage{xcolor}

\allowdisplaybreaks[4]
\begin{document}		
	\if1\blind
	{
		\title{\vspace{-0.2cm} Efficient learning using \(U\)-statistics with a valid instrumental variable}
		\author{Shuyuan Chen, Yifan Cui\thanks{This paper will appear in the Festschrift in honor of Professor Michael Kosorok.}}
		\date{Zhejiang University, Hangzhou, China    \vspace{-1cm}} 
		\maketitle
	} \fi

	\if0\blind
	{
		\bigskip
		\bigskip
		\bigskip
		\begin{center}
			{\LARGE\bf Efficient learning using \(U\)-statistics with a valid instrumental variable}
		\end{center}
		\medskip
	} \fi

		\begin{abstract}
		\(U\)-statistics provide a principled way to compare potential outcomes across treatment groups, especially for rank-type estimands such as the probabilistic index and win ratio. However, most of the existing methods rely on the strong assumption of no unmeasured confounding. In this paper, we extend \(U\)-statistic estimation to settings with hidden confounders by leveraging instrumental variables. We consider three target populations: overall, complier, and nudge, and present identification results under appropriate structural assumptions. Building upon the framework of debiased machine learning, we derive semiparametric efficient influence functions for these estimands and introduce a tailored cross-fitting strategy that facilitates theoretical analysis. The resulting estimators are asymptotically normal and achieve the semiparametric efficiency bound, thereby enabling valid inference for the target causal estimands.		
		\end{abstract}
	
	\begin{bibunit} 
        \section{Introduction}
%	\subsection{Background}
Causal inference is an important area in statistics, supported by substantial theoretical development and a wide range of applications in medicine, economics, and social sciences \citep{rubin1974estimating, robins1994estimation, hernan2020causal}. A widely adopted framework for causal inference is the potential outcome framework, where each unit or subject is associated with two potential outcomes: $Y(0)$ and $Y(1)$, corresponding to the outcomes under control and treatment conditions, respectively. 	
An important goal is the estimation of causal parameters, such as the average treatment effect 
$\mathbb{E}[Y(1) - Y(0)]$, which captures the expected contrast in outcomes under universal treatment versus universal control.

However, in certain settings, researchers might be interested in causal estimands that compare the marginal distributions of potential outcomes under
treatment and control, rather than focusing solely on their mean difference.
A prominent approach for estimating such estimands is the use of \(U\)-statistics \citep{wilcoxon1945individual, hoeffding1948class, arcones1993limit}, which are evaluated on pairs of independent observations. A notable example is the \emph{probabilistic index} \citep{thas2012probabilistic}, which quantifies the probability that a randomly selected treated individual has a better outcome than a randomly selected untreated individual. Other leading examples include the \emph{net benefit} \citep{vickers2006decision} and the \emph{win ratio} \citep{pocock2012win}, both widely used in clinical and decision-making contexts.

Recent work has extended this class of statistics to the causal inference setting, enabling principled comparisons of potential outcomes between the treatment and control groups \citep{mao2018causal}. Building on this foundation, several doubly robust estimators based on \(U\)-statistics have been developed \citep{zhang2019estimating, yin2024highly}, combining model flexibility with robustness to model misspecification.

Furthermore, \citet{escanciano2022machine} developed debiased machine learning (DML) and cross-fitting procedures adopting \( U \)-statistics. This framework can be viewed as a natural extension of the earlier work by \citet{kennedy2016semiparametric} and \citet{Chernozhukov2018}, which enable valid inference even in complex settings where traditional plug-in methods may fail. The resulting estimators are asymptotically normal and root-\(n\) consistent under mild conditions, making DML particularly well-suited for modern causal inference problems.

While the aforementioned studies offer a thorough investigation of estimation methods based on \(U\)-statistics, their theoretical results rest on the critical assumption of no unmeasured confounding. In practice, however, this assumption is often violated, thereby posing significant challenges for causal inference. 
To address the presence of hidden confounders, instrumental variable (IV) methods have been widely adopted as a practical and effective strategy. Under the monotonicity assumption, \citet{robins1994estimation, angrist1996identification, abadie2003semiparametric} focused on identifying and estimating the local average treatment effect among compliers. More recently, \citet{wang2018bounded} developed IV methods to estimate treatment effects in the overall population by introducing an independent compliance type assumption and an effect heterogeneity assumption, respectively, and \citet{cui2021semiparametric}  established optimal treatment regimes for the overall population by introducing the no unmeasured common effect modifier assumption. 
Building on this line of work, \citet{tchetgen2024nudge} relaxed the monotonicity assumption in \citet{angrist1996identification} and established identification of the nudge treatment effect in cross-sectional settings involving mixtures of compliers and defiers.
Therefore, incorporating IV techniques into the estimation using \( U \)-statistics is a developing area of research, which seeks to extend the robustness and applicability of rank-based causal inference methods to more complicated observational settings.

%	\subsection{Our contributions}
Building on existing work, we develop a DML framework for estimating causal estimands using \(U\)-statistics in the IV setting. In Section~\ref{sec: identification}, we define the causal estimands for the overall, complier, and nudge populations and present identification results for these target parameters.  
In Section~\ref{sec: semiparametric theory}, we leverage semiparametric theory \citep{vandervaart1998asymptotic, tsiatis2006semiparametric} to derive the efficient influence functions (EIFs) for the statistics mentioned in Section~\ref{sec: identification}. In Section~\ref{sec: debiased machine Learning}, we propose a novel cross-fitting procedure using the \(U\)-statistics and compare it with the method introduced in \citet{escanciano2022machine}.
In Section~\ref{sec: theoretical results}, we establish the asymptotic normality of the proposed augmented estimators. Finally, we conclude the paper with a discussion in Section~\ref{sec: discussion}.	

\section{The Identification Framework}\label{sec: identification}
\subsection{Identifying Assumptions}
The observed data consist of \( O:= (Z, A, L, Y) \), where \( Z \) is a binary instrumental variable, \( A \) is a binary treatment indicator, \( L \) is a vector of observed covariates, and \( Y \) is the outcome of interest. Let \( U \) denote a vector of unmeasured confounders.  
We adopt the potential outcomes framework of \citet{neyman1923applications,rubin1974estimating}. Let \( Y(a, z) \) denote the potential outcome under treatment \( A = a \) and instrument \( Z = z \), and define \( Y(a) \) as the potential outcome under treatment \( A = a \), and \( A(z) \) as the potential treatment under the instrumental intervention $Z=z$.

Next, we define the potential compliance type as \(C\), which takes values in \(\{\textit{nt}, \textit{at}, \textit{de}, \textit{co}\}\), where \textit{nt} denotes never-takers, \textit{at} always-takers, \textit{de} defiers, and \textit{co} compliers.
The potential treatment assignment \(A(z)\) is fully determined by the compliance type \(C\) and the current instrument value, as specified below:
\begin{align*}
	&A(0) = 0,\quad A(1) = 0,\quad \text{if } C = \textit{nt}; \\
	&A(0) = 1,\quad A(1) = 1,\quad \text{if } C = \textit{at}; \\
	&A(0) = 1,\quad A(1) = 0,\quad \text{if } C = \textit{de}; \\
	&A(0) = 0,\quad A(1) = 1,\quad \text{if } C = \textit{co}.
\end{align*}
In addition, we define  
\(
N := I\{A(1) \neq A(0)\},
\)
which indicates whether an individual's treatment assignment is sensitive to the instrument. In other words, this group includes all individuals whose treatment status would change under a different value of the instrument \citep{tchetgen2024nudge}.

We next introduce the key assumptions that enable the identification of causal estimands from the observed data.	
\begin{assumption}[Latent randomization]\label{as: latent randomization}
	$Y(a,z)\perp A(z)\mid L,U$, where \(U\) is unobservable.
\end{assumption}

\begin{assumption}[Exclusion restriction]\label{as: exclusion criterion}
	$Z$ can only influence $Y$ through $A$. Formally, $Y(a,z)=Y(a)$. 
\end{assumption}

\begin{assumption}[IV independence]\label{as: IV independence}
	$Z\perp \{Y(0),Y(1),A(0),A(1),U\}\mid L$.
\end{assumption}

\begin{assumption}[Consistency]\label{as: consistency}
	The outcome satisfies $Y=Y(A,Z)$, and the treatment satisfies $A=A(Z)$. The potential outcome $Y(a,z)$ is not affected by the treatment assigned to other units.
\end{assumption}

\begin{assumption}[Independent compliance type]\label{as: independent compliance type}
	\(\mathbb E[A\mid Z=1,L,U]-\mathbb E[A\mid Z=0,L,U]\perp U\mid L\).
\end{assumption}
These assumptions are commonly adopted in \citet{wang2018bounded} to estimate the causal effects in the overall population.
Assumption~\ref{as: latent randomization} posits the existence of a set of unmeasured confounders \(U\) such that, conditional on the observed covariates $L$ and the unmeasured confounders \(U\), there is no residual confounding.
Assumption~\ref{as: exclusion criterion} requires that the instrument affects the outcome exclusively through its effect on the treatment, without any direct causal pathway.
Assumption~\ref{as: IV independence} states that the instrument $Z$ is independent of the potential outcomes, potential treatments, and unobserved confounders, given the observed covariates $L$.
Assumption~\ref{as: independent compliance type}, proposed by \citet{wang2018bounded,wang2023instrumental}, asserts that the difference in treatment probabilities between $Z=1$ and $Z=0$ is independent of the unmeasured confounder, conditional on the observed covariates.

\begin{assumption}[Conditional positivity]\label{as: positivity}
	There exists a positive scalar $\epsilon_0$ such that 
	$\epsilon_0\leq \Pr(Z=1\mid L)\leq 1-\epsilon_0$ and $|\mathbb E[A\mid Z=1,L,U]-\mathbb E[A\mid Z=0,L,U]|\geq \epsilon_0$ almost surely.
\end{assumption}

\begin{assumption}[Marginal positivity] \label{as: positivity 2}
	There exists a positive scalar $\epsilon_0$ such that 
	$\epsilon_0\leq \Pr(Z=1\mid L)\leq 1-\epsilon_0$ almost surely, and $\Pr(A(1)>A(0))\neq \Pr(A(1)<A(0))$.
\end{assumption}

\begin{assumption}[Monotonicity]\label{as: monotonicity}
	$A(1)\geq A(0)$.
\end{assumption}	

\begin{assumption}[Nudge compliance type]\label{as: independent compliance type nudge}
	$C\perp  \{U,L\}\mid N=1$, and $C\perp Y(a)\mid L,U$.
\end{assumption}
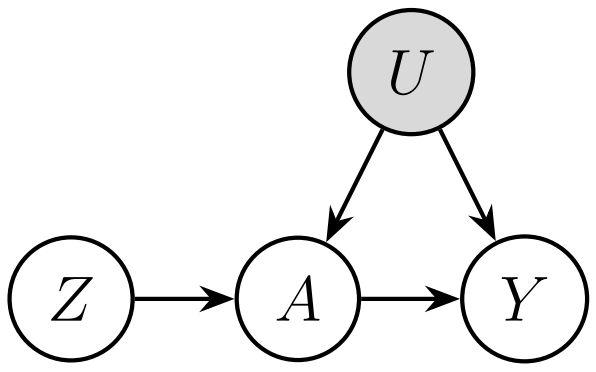
\begin{figure}
	\centering
	\begin{tikzpicture}[>=Stealth, node distance=1cm, thick]
		% Nodes
		\node (Z) [draw, circle] at (-1.5,0) {$Z$};
		\node (A) [draw, circle] at (0,0) {$A$};
		\node (D) [draw, circle] at (1.5,0) {$Y$};
		\node (U) [draw, circle, fill=gray!30] at (0.75,1.5) {\(U\)};
		% Arrows
		\draw[->] (Z) -- (A);
		\draw[->] (A) -- (D);
		\draw[->] (U) -- (A);
		\draw[->] (U) -- (D);
	\end{tikzpicture}
	\caption{Causal DAG conditional on $L$}
	\label{fig: DAG representation}
\end{figure}
Assumptions~\ref{as: positivity} and \ref{as: positivity 2} ensure that each subpopulation has a positive probability of receiving both levels of the instrument, a prerequisite for the stable estimation of the propensity score. 
Assumption~\ref{as: monotonicity} rules out the existence of defiers in the population. This assumption, originally proposed by \citet{angrist1996identification}, is crucial for identifying causal effects within the complier subpopulation.

Assumption~\ref{as: independent compliance type nudge} asserts that, conditional on both observed and latent confounders, the compliance type is independent of the potential outcomes. Moreover, conditional on being a complier or defier, an individual's compliance type is further assumed to be independent of both observed and unmeasured confounders. This assumption, introduced by \citet{tchetgen2024nudge}, enables the identification of causal effects within the nudge subpopulation.

Figure~\ref{fig: DAG representation} illustrates a directed acyclic graph (DAG) representing the IV framework conditional on covariates \(L\). The arrows represent assumed causal relationships. 
Specifically, \(Z\) affects \(A\), which in turn affects \(Y\). However, \(U\), which is unmeasured, confounds the relationship between \(A\) and \(Y\). The key identifying assumption is that \(Z\) is independent of \(U\) conditional on \(L\) and influences \(Y\) only through its effect on \(A\). This structure justifies the use of \(Z\) as an instrument for \(A\) in estimating the causal effect of \(A\) on \(Y\).

\subsection{Nonparametric Identification}
Let \( h\{\cdot, \cdot\} \) be a user-specified kernel function.
Our focus lies on the following causal estimands, considered within the overall population, the complier subpopulation, and the nudge group.
\begin{align}
	&\psi_{ov}^o := \mathbb{E}[h\{Y_1(1),Y_2(0)\}],\label{eq: defn of overall U-statistics}\\
	&\psi_{co}^o := \mathbb{E}[h\{Y_1(1),Y_2(0)\}\mid A_1(1)> A_1(0), A_2(1)> A_2(0)],\label{eq: defn of complier U-statistics}\\
	&\psi_{nu}^o := \mathbb{E}[h\{Y_1(1),Y_2(0)\} \mid N_1 = 1,\; N_2 = 1]. \label{eq: defn of nudge U-statistics}
\end{align}
The expectations are taken over two independent copies of the potential outcomes. 
The quantity \( \psi_{ov}^o \) is defined in the overall population, 
\( \psi_{co}^o \) is defined within the population of compliers, 
and \( \psi_{nu}^o \) is defined within the nudge population, 
which consists of individuals whose treatment decisions are affected by the instrumental variable.

A notable example is the \textit{probabilistic index}, which arises when \( h\{x, y\} = I\{x \geq y\} \), yielding \( \psi_{ov}^o = \Pr(Y_1(1) \geq Y_2(0)) \). For continuous outcomes, this quantity equals \(0.5\) when the two potential outcome distributions are identical.
Next, we define the nuisance functions required for the identification of the treatment effect in the overall population.	
% \begin{align*}
	% 	&f^o(L):=\Pr(Z=1\mid L),\quad f^o(z\mid  L):=\Pr(Z=z\mid L),\\
	% 	&\kappa^o(L):=\Pr(A=1\mid Z=1,L)-\Pr(A=1\mid Z=0,L),\\
	% 	&\omega^o(L):=\Pr(A=1\mid Z=0,L),\\
	% 	&\eta^o(1,t):=\mathbb{E}\left[\dfrac{2Z-1}{f^o(Z\mid  L)}\dfrac{A-1}{\kappa^o(L)}h\{t,Y\}\right],\quad
	% 	\eta^o(2,t):=\mathbb{E}\left[\dfrac{2Z-1}{f^o(Z\mid  L)}\dfrac{A}{\kappa^o(L)}h\{Y,t\}\right],\\
	% 	&\xi^o(1,L):=\mathbb{E}\left[A\eta^o(1,Y)\middle|    Z=0,L\right],\quad
	% 	\xi^o(2,L):=\mathbb{E}\left[(A-1)\eta^o(2,Y)\middle|    Z=0,L\right],\\
	% 	&\gamma^o(1,L):=\mathbb{E}\left[\dfrac{2Z-1}{f^o(Z\mid  L)}\dfrac{A}{\kappa^o(L)}\eta^o(1,Y)\middle|  L\right],\\
	% 	&\gamma^o(2,L):=\mathbb{E}\left[\dfrac{2Z-1}{f^o(Z\mid  L)}\dfrac{A-1}{\kappa^o(L)}\eta^o(2,Y)\middle|  L\right].
	% \end{align*}
\begin{align*}
	&f^o(L) := \Pr(Z = 1 \mid L), \quad f^o(z \mid L) := \Pr(Z = z \mid L), \\
	&\kappa^o(L) := \Pr(A = 1 \mid Z = 1, L) - \Pr(A = 1 \mid Z = 0, L), \\
	&\omega^o(L) := \Pr(A = 1 \mid Z = 0, L), \\
	&\eta^o(1, t) := \mathbb{E} \left[ \frac{2Z - 1}{f^o(Z \mid L)} \cdot \frac{A - 1}{\kappa^o(L)} \cdot h\{t, Y\} \right], \\
	&\eta^o(2, t) := \mathbb{E} \left[ \frac{2Z - 1}{f^o(Z \mid L)} \cdot \frac{A}{\kappa^o(L)} \cdot h\{Y, t\} \right], \\
	&\xi^o(1, L) := \mathbb{E} \left[ A \cdot \eta^o(1, Y) \,\middle|\, Z = 0, L \right], \\
	&\xi^o(2, L) := \mathbb{E} \left[ (A - 1) \cdot \eta^o(2, Y) \,\middle|\, Z = 0, L \right], \\
	&\gamma^o(1, L) := \mathbb{E} \left[ \frac{2Z - 1}{f^o(Z \mid L)} \cdot \frac{A}{\kappa^o(L)} \cdot \eta^o(1, Y) \,\middle|\, L \right], \\
	&\gamma^o(2, L) := \mathbb{E} \left[ \frac{2Z - 1}{f^o(Z \mid L)} \cdot \frac{A - 1}{\kappa^o(L)} \cdot \eta^o(2, Y) \,\middle|\, L \right].
\end{align*}
Define the inverse probability weighting (IPW) $U$-statistic kernel as
\begin{align*}
	G_{ov}^{ipw}(O_1,O_2;f,\kappa):=\dfrac{2Z_1-1}{f(Z_1\mid  L_1)}\dfrac{A_1}{\kappa(L_1)}\dfrac{2Z_2-1}{f(Z_2\mid  L_2)}\dfrac{A_2-1}{\kappa(L_2)}h\{Y_1,Y_2\}. 
\end{align*}
Now, we state the identification strategy as follows.
\begin{theorem}\label{thm: identification overall}
	Under Assumptions~\ref{as: latent randomization}--\ref{as: positivity}, 
	suppose that $O_1$, $O_2$ are two independent observations. Then the overall causal estimand in Equation~\eqref{eq: defn of overall U-statistics} satisfies
	\begin{align*}
		\psi_{ov}^o &=\mathbb{E}\left[G_{ov}^{ipw}(O_1,O_2;f^o,\kappa^o)\right].
	\end{align*}
	Furthermore, the nuisance functions $\eta^o(\cdot,t)$ and $\gamma^o(\cdot,L)$ satisfy
	\begin{align*}
		&\eta^o(1,t)=\mathbb{E}[h\{t,Y(0)\}],&&\eta^o(2,t)=\mathbb{E}[h\{Y(1),t\}],\\
		&\gamma^o(1,L)=\mathbb{E}[h\{Y_1(1),Y_2(0)\}\mid  L_1=L],&&
		\gamma^o(2,L)=\mathbb{E}[h\{Y_1(1),Y_2(0)\}\mid  L_2=L].
	\end{align*}
\end{theorem}
In particular, when $h\{x,y\}=I\{x\geq y\}$, $\eta^o(1,t)=\Pr(Y(0)\leq t)$ is the cumulative distribution function of $Y(0)$, and $\eta^o(2,t)=\Pr(Y(1)\geq t)$ is the survival function of $Y(1)$.
Next, we define the nuisance functions required for identification of  $\psi_{co}^o$ in Equation~\eqref{eq: defn of complier U-statistics} as
\begin{align*}
	&\pi^o(Z,L):=\Pr(A=1\mid Z,L),\\	
	&f^o(L)=\Pr(Z=1\mid L),&&f^o(z\mid  L)=\Pr(Z=z\mid L),\\
	&\lambda^o(1,t):=\mathbb{E}\left[\dfrac{2Z-1}{f^o(Z\mid L)}(A-1)h\{t,Y\}\right],&&
	\lambda^o(2,t):=\mathbb{E}\left[\dfrac{2Z-1}{f^o(Z\mid L)}Ah\{Y,t\}\right],\\
	&\mu^o(1,Z,L):=\mathbb{E}\left[A\lambda^o(1,Y)\middle|  Z,L\right],&&
	\mu^o(2,Z,L):=\mathbb{E}\left[(A-1)\lambda^o(2,Y)\middle|  Z,L\right].
\end{align*}
% $\pi^o(Z,L)$ describe the structure of compliance type, while $f^o(L)$ represents the structure of
Denote the denominator component as
\begin{equation}\label{eq: denominator}
	%		\psi_{den}^o:=\mathbb{E}[\pi^o(1,L)-\pi^o(0,L)].
	\psi_{den}^o:=\mathbb{E}[I\{A(1)>A(0)\}-I\{A(1)<A(0)\}].
\end{equation}
Define the IPW \(U\)-statistic kernel as
\begin{align*}
	G_{num}^{ipw}(O_1,O_2;f):=\dfrac{(2Z_1-1)A_1}{f(Z_1\mid L_1)}\cdot\dfrac{(2Z_2-1)(A_2-1)}{f(Z_2\mid L_2)}h\{Y_1,Y_2\}.
\end{align*}
\begin{theorem}\label{thm: identification complier}
	Under Assumptions~\ref{as: latent randomization}--\ref{as: consistency}, \ref{as: positivity 2}, and~\ref{as: monotonicity},  
	suppose that $O_1$ and $O_2$ are two independent observations.  
	Then the causal estimands defined in Equations~\eqref{eq: defn of complier U-statistics} and~\eqref{eq: denominator} satisfy
	\begin{align*}
		\psi_{co}^o = \frac{\mathbb{E}[G_{num}^{\mathrm{ipw}}(O_1, O_2; f^o)]}{\left(\psi_{den}^o\right)^2}, \quad
		\psi_{den}^o = \mathbb{E}[\pi^o(1, L) - \pi^o(0, L)].
	\end{align*}
	Furthermore, the nuisance functions $\lambda^o(1,t)$ and $\lambda^o(2,t)$ satisfy
	\begin{align*}
		\lambda^o(1, t) = \mathbb{E}\left[h\{t, Y(0)\} \cdot I\{A(1) > A(0)\}\right], \quad
		\lambda^o(2, t) = \mathbb{E}\left[h\{Y(1), t\} \cdot I\{A(1) > A(0)\}\right].
	\end{align*}
\end{theorem}
\begin{theorem}\label{thm: identification nudge}
	Under Assumptions~\ref{as: latent randomization}--\ref{as: consistency}, \ref{as: positivity 2}, and~\ref{as: independent compliance type nudge}, suppose that $O_1$, $O_2$ are two independent observations. Then the causal estimand in Equation~\eqref{eq: defn of nudge U-statistics} satisfies
	\begin{align*}
		\psi_{nu}^o =\mathbb{E}[G_{num}^{ipw}(O_1,O_2;f^o)]/(\psi_{den}^o)^2.
	\end{align*}
\end{theorem}

Theorem~\ref{thm: identification complier} admits the following extension.
When there are no unmeasured confounders and all subjects are compliers, the IV setting reduces to the standard causal inference framework. Formally, this corresponds to the case where \( A(Z) = Z \), and hence \( A = Z \). Under this condition, it follows that \( \pi(Z, L) = Z \), which implies \( \psi_{den}^o = 1 \) and \( \kappa^o(L) \equiv 1 \). The following corollary to Theorem~\ref{thm: identification complier} recovers a result previously established by \citet{mao2018causal}.

\begin{corollary}\label{cor: identification NUC}
	Under Assumptions~\ref{as: latent randomization}--\ref{as: consistency} and~\ref{as: positivity 2}, suppose that \( A(Z) = Z \). Then the following equality holds:
	\begin{align*}
		\psi_{co}^o = \psi_{ov}^o 
		% &= \mathbb{E}[G_{num}^{\mathrm{ipw}}(O_1, O_2; f^o)] 
		% = \mathbb{E}[G_{ov}^{\mathrm{ipw}}(O_1, O_2; f^o, \kappa^o)] \\
		&= \mathbb{E} \left[ 
		\frac{A_1}{f^o(A_1 \mid L_1)} \cdot 
		\frac{1 - A_2}{f^o(A_2 \mid L_2)} \cdot 
		h\{Y_1, Y_2\} 
		\right].
	\end{align*}
\end{corollary}

\section{Semiparametric Theory}\label{sec: semiparametric theory}
We evaluate efficiency for the identified observed-data functionals in the unrestricted nonparametric model. The causal assumptions are used for identification, without imposing further observed-data restrictions in this efficiency calculation.
Throughout this section, assume that $\mathbb E[h\{Y_1,Y_2\}^2]<\infty$.
We employ the semiparametric theory summarized in Chapter 25 of \citet{vandervaart1998asymptotic} to derive the efficient influence functions for the causal estimands in the overall, complier, and nudge populations in Equations~\eqref{eq: defn of overall U-statistics}--\eqref{eq: defn of nudge U-statistics}. To facilitate efficient estimation, we first summarize the key nuisance functions necessary for identifying the target estimands.
For estimating \(\psi_{ov}^o\) in Equation~\eqref{eq: defn of overall U-statistics}, the relevant set of nuisance functions consists of
\begin{equation}\label{eq: nuisance function overall}
	\alpha := \{ \gamma(\cdot,L),\, \xi(\cdot,L),\, \kappa(L),\, \omega(L),\, f(L) \}.
\end{equation}
In contrast, the set of nuisance functions required to identify \(\psi_{co}^o\) and \(\psi_{den}^o\) in Equations~\eqref{eq: defn of complier U-statistics} and~\eqref{eq: denominator} consists of
\begin{equation}\label{eq: nuisance function complier}
	\beta := \{ \mu(\cdot,Z, L),\, \pi(Z, L),\, f(L) \}.
\end{equation}
It is important to note that \(\alpha\) does not include \(\eta(1,t)\) and \(\eta(2,t)\), and \(\beta\) does not include \(\lambda(1,t)\) and \(\lambda(2,t)\), since these nuisance functions only appear as intermediate components in the representations of the EIFs.
We now proceed to derive the EIFs for \(\psi_{ov}^o\) and \(\psi_{co}^o\).
\begin{theorem}%[EIF for overall counterfactual \(U\)-statistics]
	\label{thm: EIF overall}
	Under Assumptions~\ref{as: latent randomization}--\ref{as: positivity}, the EIF for $\psi_{ov}^o $ is given by
	\begin{align}
		\varphi_{ov}(O)
		:=&\dfrac{2Z-1}{f^o(Z\mid  L)}\dfrac{A}{\kappa^o(L)}\eta^o(1,Y)
		+\dfrac{2Z-1}{f^o(Z\mid  L)}\dfrac{A-1}{\kappa^o(L)}\eta^o(2,Y)-2\psi_{ov}^o\notag
		\\&+\left(1-\dfrac{2Z-1}{f^o(Z\mid  L)}\dfrac{A-\omega^o(L)}{\kappa^o(L)}\right)
		\gamma^o(1,L)-
		\dfrac{2Z-1}{f^o(Z\mid L)}
		\dfrac{\xi^o(1,L)}{\kappa^o(L)}\label{eq: EIF overall}
		\\&+\left(1-\dfrac{2Z-1}{f^o(Z\mid  L)}\dfrac{A-\omega^o(L)}{\kappa^o(L)}\right)
		\gamma^o(2,L)-
		\dfrac{2Z-1}{f^o(Z\mid L)}
		\dfrac{\xi^o(2,L)}{\kappa^o(L)}.\notag
	\end{align}
\end{theorem}
%	Intuitively speaking, now we want to train 

\begin{theorem}%[EIF for complier counterfactual \(U\)-statistics]
	\label{thm: EIF complier}
	Under Assumptions~\ref{as: latent randomization}--\ref{as: consistency}, \ref{as: positivity 2}--\ref{as: monotonicity}, the EIF for $\psi_{co}^o $ is given by	
	\begin{align}
		\varphi_{co}(O)
		:=&\dfrac{1}{(\psi_{den}^o)^2}\dfrac{(2Z-1)A}{f^o(Z\mid L)}\lambda^o(1,Y)
		+\dfrac{1}{(\psi_{den}^o)^2}\dfrac{(2Z-1)(A-1)}{f^o(Z\mid L)}\lambda^o(2,Y)\notag\\
		&-\dfrac{2\psi_{co}^o}{\psi_{den}^o}\cdot\left\{\dfrac{2Z-1}{f^o(Z\mid L)}A
		+\left(1-\dfrac{Z}{f^o(L)}\right)\pi^o(1,L)
		-\left(1-\dfrac{1-Z}{1-f^o(L)}\right)\pi^o(0,L)\right\}\notag\\
		&+\dfrac{1}{(\psi_{den}^o)^2}\left\{\left(1-\dfrac{Z}{f^o(L)}\right)\mu^o(1,1,L)-\left(1-\dfrac{1-Z}{1-f^o(L)}\right)\mu^o(1,0,L)\right\} \label{eq: EIF complier}\\
		&+\dfrac{1}{(\psi_{den}^o)^2}\left\{\left(1-\dfrac{Z}{f^o(L)}\right)\mu^o(2,1,L)-\left(1-\dfrac{1-Z}{1-f^o(L)}\right)\mu^o(2,0,L)\right\}.\notag
	\end{align}
    Under the identifying assumptions for the nudge population, the same observed-data functional and hence the same EIF apply to $\psi_{nu}^o$.
\end{theorem}
As a direct consequence of Theorem~\ref{thm: EIF complier}, we obtain the following corollary by considering the special case where the treatment assignment is identical to the instrument, i.e., \( A(Z) =   Z \). This setting assumes full compliance and the absence of unmeasured confounding, leading to a simplified form of the EIFs for both \(\psi_{ov}^o\) and \(\psi_{co}^o\), thereby recovering a result previously established by \citet{mao2018causal}.
\begin{corollary}%[EIF for complier counterfactual \(U\)-statistics]
	\label{cor: EIF NUC}
	Under Assumptions~\ref{as: latent randomization}--\ref{as: consistency}, \ref{as: positivity 2}--\ref{as: monotonicity}, suppose that $A(Z)= Z$. In this setting,
	\begin{align*}
		&\lambda^o(1,t)=\mathbb{E}[\mathbb{E}\left[h\{t,Y\}\mid A=0,L\right]],&&
		\lambda^o(2,t)=\mathbb{E}[\mathbb{E}\left[h\{Y,t\}\mid A=1,L\right]],\\
		&\mu^o(1,1,L)=\mathbb{E}[\lambda^o(1,Y)\mid A=1,L],&&
		\mu^o(1,0,L)= 0,\\
		&\mu^o(2,0,L)=-\mathbb{E}[\lambda^o(2,Y)\mid A=0,L],&&
		\mu^o(2,1,L)= 0.
	\end{align*}
	Then the EIF for $\psi_{co}^o$ is given by	
	\begin{align}
		\varphi(O)
		:=&\dfrac{A}{f^o(L)}\lambda^o(1,Y)
		+\dfrac{1-A}{1-f^o(L)}\lambda^o(2,Y)-2\psi_{co}^o \label{eq: EIF NUC}\\
		&+\left(1-\dfrac{A}{f^o(L)}\right)\mu^o(1,1,L)
		-\left(1-\dfrac{1-A}{1-f^o(L)}\right)\mu^o(2,0,L).\notag
	\end{align}
\end{corollary}

%	First, we partition the samples into \( L \) sets, \( \mathcal{C} = \{C_1, \ldots, C_L\} \). Then, \( \mathcal{C}^2 \) is a partition of all pairs of observations. Since we can focus on \(U\)-statistics with symmetric kernels, we use the partition of the set \( \{(i, j) \in \mathcal{C}^2 : i < j\} \) into \( K = L(L+1)/2 \) groups, \( \mathcal{I} = \{I_1, \ldots, I_K\} \).
%	Given a partition \( \mathcal{I} \), let \( \alpha_k \) be the nuisance vector for constructed using observations not present in the pairs in \( I_k \), and let \(\alpha=(\alpha_1,\ldots,\alpha_K)\). Define
%	\begin{equation}
	%		\mathbb{U}_{nK}[G(O_i,O_j;\alpha)]=\dfrac{1}{n(n-1)}\sum_{k=1}^K\sum_{(i,j)\in I_k}\left\{
	%		G(O_i,O_j;\alpha_k)+G(O_j,O_i;\alpha_k)\right\}
	%	\end{equation}

\section{Debiased Machine Learning}\label{sec: debiased machine Learning}
%	The empirical \( U \)-statistic is defined as
%	\[
%	\mathbb{U}_n[G(O_i, O_j)] := \frac{1}{n(n-1)} \sum_{i < j} \left\{ G(O_i, O_j) + G(O_j, O_i) \right\}.
%	\]
Next, we adopt a simplified version of the cross-fitting framework for \(U\)-statistics, as proposed by \citet{escanciano2022machine}, to construct debiased estimators for the overall, complier, and nudge causal estimands.  
We partition the sample evenly into \(K\) folds, denoted by \(\{I_1, \ldots, I_K\}\), and assume that each fold contains \(n_K := |I_k|\) observations. For the \(k\)-th fold, we define the empirical mean and the corresponding \(U\)-statistics as follows:
\begin{align*}
	\mathbb{E}_{nk}[G(O)] &:= \frac{1}{n_K} \sum_{i \in I_k} G(O_i), \\
	\mathbb{U}_{nk}[G(O_i, O_j)] &:= \frac{1}{n_K(n_K - 1)} \sum_{\substack{i, j \in I_k, i < j}} \left\{ G(O_i, O_j) + G(O_j, O_i) \right\}.
\end{align*}
In addition, for each fold \( k = 1, \ldots, K \), we train a nuisance estimator \( \hat\alpha^{(n,k)} \) using only the data in the complement set \( I_{-k} := \bigcup_{l \neq k} I_l \), thereby maintaining independence between the nuisance estimator $\hat\alpha^{(n,k)}$ and evaluation samples $I_k$. For any nuisance vector \( \alpha \), as defined in Equation~\eqref{eq: nuisance function overall}, we define the corresponding augmented $U$-statistic kernel process as
\begin{align*}
	G_{ov}^{aug}(O_1,O_2;\alpha)
	:=&\dfrac{2Z_1-1}{f(Z_1\mid  L_1)}\dfrac{A_1}{\kappa(L_1)}\dfrac{2Z_2-1}{f(Z_2\mid  L_2)}\dfrac{A_2-1}{\kappa(L_2)}h\{Y_1,Y_2\}\\
	&+\left(1-\dfrac{2Z_1-1}{f(Z_1\mid  L_1)}\dfrac{A_1-\omega(L_1)}{\kappa(L_1)}\right)\gamma(1,L_1)
	-\dfrac{2Z_1-1}{f(Z_1\mid L_1)}\dfrac{\xi(1,L_1)}{\kappa(L_1)}\\
	&+\left(1-\dfrac{2Z_2-1}{f(Z_2\mid  L_2)}\dfrac{A_2-\omega(L_2)}{\kappa(L_2)}\right)\gamma(2,L_2)
	-\dfrac{2Z_2-1}{f(Z_2\mid L_2)}\dfrac{\xi(2,L_2)}{\kappa(L_2)}.
\end{align*}
The augmented estimator for $\psi_{ov}^o$ in Equation~\eqref{eq: defn of overall U-statistics} is defined as
\begin{equation}\label{eq: augmented estimator overall}
	\hat\psi_{ov}^{(n)}:=\dfrac{1}{K}\sum_{k=1}^K\mathbb{U}_{nk}\left[G_{ov}^{aug}(O_i,O_j;\hat \alpha^{(n,k)})\right].
\end{equation}
Next, for any fixed fold \( k = 1, \ldots, K \), the nuisance estimators \( \hat\beta^{(n,k)} \) are trained using only the observations outside of \( I_k \). For any nuisance vector \( \beta \), as defined in Equation~\eqref{eq: nuisance function complier}, we define the corresponding augmented $U$-statistic kernel processes as
\begin{align*}
	G_{num}^{aug}(O_1,O_2;\beta)
	:=\;&\frac{(2Z_1 - 1)A_1}{f(Z_1 \mid L_1)} \cdot \frac{(2Z_2 - 1)(A_2 - 1)}{f(Z_2 \mid L_2)} h\{Y_1,Y_2\} \\
	&+ \left\{ \left(1 - \frac{Z_1}{f(L_1)} \right) \mu(1,1,L_1)
	- \left(1 - \frac{1 - Z_1}{1 - f(L_1)} \right) \mu(1,0,L_1) \right\} \\
	&+ \left\{ \left(1 - \frac{Z_2}{f(L_2)} \right) \mu(2,1,L_2)
	- \left(1 - \frac{1 - Z_2}{1 - f(L_2)} \right) \mu(2,0,L_2) \right\}, \\
	G_{den}^{aug}(O;\beta)
	:=\;& \frac{2Z - 1}{f(Z \mid L)} A
	+ \left(1 - \frac{Z}{f(L)} \right) \pi(1, L)
	- \left(1 - \frac{1 - Z}{1 - f(L)} \right) \pi(0, L).
\end{align*}
Notably, the function \( G_{num}^{aug}(O_1, O_2; \beta) \) is defined jointly over two independent observations \( O_1 \) and \( O_2 \), while \( G_{den}^{aug}(O; \beta) \) is defined on a single observation \( O \).
Accordingly, the augmented estimators for \( \psi_{co}^o \) and $\psi_{den}^o$ in Equations~\eqref{eq: defn of complier U-statistics} and~\eqref{eq: denominator} are defined as
\begin{equation}\label{eq: augmented estimator complier}
	\begin{aligned}
		&\hat\psi_{co}^{(n)}:=\frac{1}{K}\sum_{k=1}^K\mathbb{U}_{nk}\left[
		G_{num}^{aug}(O_1,O_2;\hat \beta^{(n,k)})
		\right]\left/\left(\hat\psi_{den}^{(n)}\right)^2\right.,\\
		&\hat\psi_{den}^{(n)}:=\frac{1}{K}\sum_{k=1}^K\mathbb{E}_{nk}\left[
		G_{den}^{aug}(O;\hat \beta^{(n,k)})
		\right].
	\end{aligned}
\end{equation}
The left graph and right table in Figure~\ref{fig: cross-fitting} illustrate the structure of the cross-fitting procedure in \citet{escanciano2022machine}.
The components \(C_1, \ldots, C_9\) represent the nine submatrices formed by the cross-product of the three folds, i.e., each \(C_k\) corresponds to a specific pair of folds used for calculating \(U\)-statistics.
The left figure displays a \(21 \times 21\) matrix illustrating the sample pairings used in the estimation procedure when the sample size is \(n = 21\) and the number of the cross-fitting folds is \(K = 3\). The black squares along the diagonal indicate pairs of the same sample, which cannot be used to calculate the \(U\)-statistic to avoid self-pairing or duplication bias. The thick lines divide the samples into three folds, labeled \(I_1, I_2,\) and \(I_3\).
The table on the right highlights in gray the samples used for nuisance function estimation within each fold. This delineation ensures that the nuisance estimation procedure remains independent of the samples utilized for computing the \(U\)-statistic in the corresponding fold.

The standard cross-fitting approach uses all off-diagonal sample pairs, whereas our proposed scheme uses only within-fold pairs from the diagonal blocks \(C_1, C_5, C_9\) in Figure~\ref{fig: cross-fitting}. This restriction offers several advantages. First, it reduces the number of nuisance function evaluations across different folds, which simplifies implementation and lowers computational cost, especially when employing complex machine learning algorithms. Second, each nuisance estimator is trained on the complement of a single fold, ensuring equally sized training samples. Although only a subset of all sample pairs is used for computing the \(U\)-statistic, we demonstrate in the next section that the proposed method still attains the semiparametric efficiency bound, preserving statistical optimality while improving computational efficiency.

%The standard cross-fitting approach uses all off-diagonal sample pairs, whereas our proposed scheme uses only within-fold pairs from the diagonal blocks \(C_1, C_5, C_9\) in Figure~\ref{fig: cross-fitting}. This restriction simplifies implementation and reduces computational cost. Although only a subset of all sample pairs is used for computing the \(U\)-statistic, we demonstrate in the next section that the proposed method still attains the semiparametric efficiency bound, preserving statistical optimality while improving computational efficiency.

\begin{figure}
	\centering
	\begin{minipage}[t]{0.45\textwidth}
		\centering
		\resizebox{\linewidth}{!}{%
\begin{tikzpicture}[scale=0.6, every node/.style={font=\footnotesize}]
			% Parameters
			\def\n{21}
			\def\step{0.5}
			\def\steps{0.506}
			
			% Diagonal blocks
			\foreach \i in {1,...,21} {
				\fill[black] (\i*\step, \i*\step) rectangle ++(\step, \step);
				\draw[black] (\i*\step, \i*\step) rectangle ++(\step, \step);
			}
			
			% Row labels
			\foreach \i in {1,...,\n} {
				\pgfmathtruncatemacro{\label}{\i}
				\node[left] at (0, \i*\steps + 0.5*\steps) {\label};
			}
			
			% Column labels
			\foreach \j in {1,...,\n} {
				\node[above, rotate=90] at (\j*\steps + \steps, 0) {\j};
			}
			
			% Fold boundaries
			\draw[very thick] (1*\step, 8*\step) -- (22*\step, 8*\step);
			\draw[very thick] (1*\step, 15*\step) -- (22*\step, 15*\step);
			\draw[very thick] (8*\step, 1*\step) -- (8*\step, 22*\step);
			\draw[very thick] (15*\step, 1*\step) -- (15*\step, 22*\step);
			
			% Fold labels
			\node[left] at (-1, 4*\steps) {$I_1$};
			\node[left] at (-1, 11*\steps) {$I_2$};
			\node[left] at (-1, 18*\steps) {$I_3$};
			\node[above] at (4*\steps, -1) {$I_1$};
			\node[above] at (11*\steps,-1) {$I_2$};
			\node[above] at (18*\steps,-1) {$I_3$};
			
			% Component labels
			\node at (4*\step, 6*\step) {$C_1$};
			\node at (4*\step, 12.5*\step) {$C_2$};
			\node at (4*\step, 19.5*\step) {$C_3$};
			
			\node at (11*\step, 12.5*\step) {$C_5$};
			\node at (11*\step, 19.5*\step) {$C_6$};
			\node at (18*\step, 19.5*\step) {$C_9$};
			
			\node at (6*\step, 4*\step) {$C_1$};
			\node at (12.5*\step, 4*\step) {$C_4$};
			\node at (19.5*\step, 4*\step) {$C_7$};
			
			\node at (12.5*\step, 11*\step) {$C_5$};
			\node at (19.5*\step, 11*\step) {$C_8$};
			\node at (19.5*\step, 18*\step) {$C_9$};
		\end{tikzpicture}%
}
		%			\caption*{(a) Cross-fitting structure}
	\end{minipage}
	\hfill
	\begin{minipage}[t]{0.5\textwidth}
		\centering\vspace{-200pt}
		\renewcommand{\arraystretch}{1.2}
		\begin{tabular}{c ccc}
			\toprule
			\textbf{Component} & $I_1$ & $I_2$ & $I_3$ \\
			\midrule
			$C_1$ &         & \cellcolor{gray!20} & \cellcolor{gray!20} \\
			$C_2$ &         &         & \cellcolor{gray!20} \\
			$C_3$ &         & \cellcolor{gray!20} &         \\
			$C_4$ &         &         & \cellcolor{gray!20} \\
			$C_5$ & \cellcolor{gray!20} &         & \cellcolor{gray!20} \\
			$C_6$ & \cellcolor{gray!20} &         &         \\
			$C_7$ &         & \cellcolor{gray!20} &         \\
			$C_8$ & \cellcolor{gray!20} &         &         \\
			$C_9$ & \cellcolor{gray!20} & \cellcolor{gray!20} &         \\
			\bottomrule
		\end{tabular}
		%			\caption*{(b) Inclusion table}
	\end{minipage}
	\caption{Cross-fitting procedure of \citet{escanciano2022machine} when $n=21$ and $K=3$.}
	\label{fig: cross-fitting}
\end{figure}

\section{Asymptotic Results}\label{sec: theoretical results}

This section establishes the asymptotic normality of the augmented estimators defined in Equations~\eqref{eq: augmented estimator overall} and~\eqref{eq: augmented estimator complier}. In addition, we provide consistent estimators for the asymptotic variances of these two classes of causal estimands. First, define the $L_2$ norms of the nuisance functions appearing in $\alpha$ as 
\begin{align*}
	&\|f\|_2^2:=\mathbb{E}[f(L)^2],\quad \|\omega\|_2^2:=\mathbb{E}[\omega(L)^2],\quad
	\|\kappa\|_2^2:=\mathbb{E}[\kappa(L)^2],\\
	&\|\gamma\|_2^2:=\sum_{s=1,2}\mathbb{E}[\gamma(s,L)^2],\quad
	\|\xi\|_2^2:=\sum_{s=1,2}\mathbb{E}[\xi(s,L)^2].
\end{align*}
Throughout this section, assume that the observations are independent and identically distributed and that $K\geq2$ is fixed. Assume that $h$ and the estimated nuisance functions are uniformly bounded, and that the estimated instrumental propensity scores are uniformly bounded away from zero and one. For the overall estimator, assume also that $|\hat\kappa^{(n,k)}(L)|$ is uniformly bounded away from zero.
\begin{theorem}\label{thm: asymptotic normality for overall}
	Under Assumptions~\ref{as: latent randomization}--\ref{as: positivity}, assume that for any fixed $k$, the functions in the nuisance vector $\hat\alpha^{(n,k)}$ satisfy 
	\begin{align*}
		&\|\hat f^{(n,k)}-f^o\|_2\cdot\{ \|\hat f^{(n,k)}-f^o\|_2+\|\hat \omega^{(n,k)}-\omega^o\|_2\\
		&\qquad+\|\hat \gamma^{(n,k)}-\gamma^o\|_2+\|\hat \xi^{(n,k)}-\xi^o\|_2\}=o_p(n^{-0.5}),\\
		&\|\hat \kappa^{(n,k)}-\kappa^o\|_2\cdot\{\|\hat \kappa^{(n,k)}-\kappa^o\|_2+\|\hat f^{(n,k)}-f^o\|_2+\|\hat \gamma^{(n,k)}-\gamma^o\|_2\}=o_p(n^{-0.5}).
	\end{align*}
	In addition, assume that $\mathbb{E}[\|\hat f^{(n,k)}-f^o\|_2^2]=o(1)$, $\mathbb{E}[\|\hat \omega^{(n,k)}-\omega^o\|_2^2]=o(1)$, $\mathbb{E}[\|\hat \kappa^{(n,k)}-\kappa^o\|_2^2]=o(1)$, $\mathbb{E}[\|\hat \gamma^{(n,k)}-\gamma^o\|_2^2]=o(1)$, $\mathbb{E}[\|\hat \xi^{(n,k)}-\xi^o\|_2^2]=o(1)$.
	Assume also that $0<(\sigma_{ov}^o)^2<\infty$.
	Then, the augmented estimator $\hat\psi_{ov}^{(n)}$ in Equation~\eqref{eq: augmented estimator overall} is locally efficient and asymptotically linear. Furthermore,
	\(\sqrt{n}\{\hat\psi_{ov}^{(n)}-\psi_{ov}^o\}/\sigma_{ov}^o\) converges in distribution to $\mathcal{N}(0,1)$, where $(\sigma_{ov}^o)^2:=\mathbb{E}[\varphi_{ov}(O)^2]$.
	Define the $k$-th fold variance estimator of $(\sigma_{ov}^o)^2$ as
	\begin{align*}
		(\hat\sigma_{ov}^{(n,k)})^2:=\dfrac{1}{n_K}\sum_{i\in I_k} \left\{\begin{aligned}
		&\dfrac{1}{n_K-1}\sum_{j\in I_k,j\neq i}\{G_{ov}^{aug}(O_i,O_j;\hat\alpha^{(n,k)})+G_{ov}^{aug}(O_j,O_i;\hat\alpha^{(n,k)})\}\\&-2\hat\psi_{ov}^{(n)}\end{aligned}\right\}^2.
	\end{align*}
	Then $(\hat\sigma_{ov}^{(n)})^2:=\sum_{k=1}^K(\hat\sigma_{ov}^{(n,k)})^2/K$ converges in probability to $(\sigma_{ov}^{o})^2$.
\end{theorem}
Notably, in the expression $\|\hat f^{(n,k)} - f^o\|_2$, the estimator $\hat f^{(n,k)}$ is treated as fixed. However, when considering the expectation $\mathbb{E}[\|\hat f^{(n,k)} - f^o\|_2^2]$, the randomness of $\hat f^{(n,k)}$ is integrated out.
Next, we also define the norms for the nuisance functions appearing in $\beta$ as
\begin{align*}
	\|\mu\|_2^2:=\sum_{s=1,2}\sum_{z=0,1}\mathbb{E}[\mu(s,z,L)^2],\quad\text{ and }\quad
	\|\pi\|_2^2:=\sum_{z=0,1}\mathbb{E}[\pi(z,L)^2].
\end{align*}

\begin{theorem}\label{thm: asymptotic normality for complier}
	Under Assumptions~\ref{as: latent randomization}--\ref{as: consistency}, \ref{as: positivity 2}--\ref{as: monotonicity}, assume that for any fixed $k$, the functions in the nuisance vector $\hat\beta^{(n,k)}$ satisfy 
	\begin{align*}
		&\|\hat f^{(n,k)}-f^o\|_2\cdot\|\hat\mu^{(n,k)}-\mu^o\|_2=o_p(n^{-0.5}),\\
		&\|\hat f^{(n,k)}-f^o\|_2\cdot\|\hat\pi^{(n,k)}-\pi^o\|_2=o_p(n^{-0.5}),\quad\|\hat f^{(n,k)}-f^o\|_2^2=o_p(n^{-0.5}).
	\end{align*}
	In addition, assume that $\mathbb{E}[\|\hat f^{(n,k)}-f^o\|_2^2]=o(1)$, $\mathbb{E}\left[\|\hat\pi^{(n,k)}-\pi^o\|_2^2\right]=o(1)$, and $\mathbb{E}[\|\hat \mu^{(n,k)}-\mu^o\|_2^2]=o(1)$.
	Assume also that $0<(\sigma_{co}^o)^2<\infty$.
	Then, the augmented estimator $\hat\psi_{co}^{(n)}$ in Equation~\eqref{eq: augmented estimator complier} is locally efficient and asymptotically linear. Furthermore, $\sqrt n\{\hat\psi_{co}^{(n)}-\psi_{co}^o\}/\sigma_{co}^o$ converges in distribution to $\mathcal{N}(0,1)$, where $(\sigma_{co}^o)^2:=\mathbb{E}[\varphi_{co}(O)^2]$.
	Define the $k$-th fold variance estimator of $(\sigma_{co}^o)^2$ as
	\begin{multline*}
		(\hat\sigma_{co}^{(n,k)})^2:=\dfrac{1}{n_K(\hat\psi_{den}^{(n)})^{4}}\times\sum_{i\in I_k} \left\{\begin{array}{c}
			\frac{1}{n_K-1}\sum_{j\in I_k,j\neq i}\{G_{num}^{aug}(O_i,O_j;\hat\beta^{(n,k)})+G_{num}^{aug}(O_j,O_i;\hat\beta^{(n,k)})\}\\
			-2\hat\psi_{co}^{(n)}\cdot\hat\psi_{den}^{(n)}\cdot 
			G_{den}^{aug}(O_i;\hat\beta^{(n,k)})
		\end{array}\right\}^2.
	\end{multline*}
	Then $(\hat\sigma_{co}^{(n)})^2:=\sum_{k=1}^K(\hat\sigma_{co}^{(n,k)})^2/K$ converges in probability to $(\sigma_{co}^{o})^2$.
\end{theorem}
These two theorems facilitate inference for both $\psi_{ov}^o$ and $\psi_{co}^o$. Notably, the asymptotic results established in Theorem~\ref{thm: asymptotic normality for complier} also apply to the nudge causal estimands $\psi_{nu}^o$, under Assumptions~\ref{as: latent randomization}--\ref{as: consistency}, \ref{as: positivity 2}, and~\ref{as: independent compliance type nudge}. Furthermore, analogous results remain valid in the special case where the instrumental variable framework simplifies to perfect compliance, i.e., $A(Z) = Z$, as discussed in Corollary~\ref{cor: identification NUC}.

\section{Discussion}\label{sec: discussion}
In this paper, we propose a novel extension of the IV framework to incorporate \(U\)-statistics, enabling the identification and estimation of pairwise causal estimands in the presence of unmeasured confounding. The proposed framework accommodates a broad class of causal estimands based on between-unit comparisons.

The proposed method admits several notable extensions beyond the current scope. First, it can be adapted to handle right-censored outcomes, which are common in survival analysis and longitudinal studies. In particular, the techniques developed by \citet{zhang2019estimating} for efficient estimation under censoring can be incorporated into our framework to ensure valid inference when event times are only partially observed.

Second, the method naturally extends to individualized treatment regimes, in which treatment assignments are allowed to depend on individual-specific covariates. Formally, we may target causal estimands of the form
\begin{align*}
	\mathbb{E}\left[h\left\{Y_1\big(g_1(L_1)\big),\, Y_2\big(g_2(L_2)\big)\right\}\right],
\end{align*}
where \(g_1(L_1)\) and \(g_2(L_2)\) are binary-valued decision functions mapping covariates to treatment assignments. This formulation is particularly relevant for evaluating individualized treatment rules and has direct applications in precision medicine \citep{zhao2012estimating, cui2021semiparametric}.

Third, our framework can be extended to accommodate proximal causal inference, where latent confounders are adjusted through observed proxy variables \citep{cui2024semiparametric,tchetgen2024introduction}. This provides a powerful tool for inference in settings where classical ignorability assumptions fail.

For all of these extensions, the EIFs and mixed bias properties of the corresponding estimators may be derived under suitable identification and regularity conditions using semiparametric theory in a manner analogous to our main results. These EIFs can then be leveraged to construct debiased or targeted maximum likelihood estimators, enabling efficient and robust inference under increasingly complex data-generating mechanisms.

\section*{Acknowledgments}

The authors were partially supported by the National Key R\&D Program of China (2024YFA1015600) and by the National Natural Science Foundation of China (12471266 and U23A2064). Correspondence to Yifan Cui (\href{mailto:cuiyf@zju.edu.cn}{cuiyf@zju.edu.cn}).

		{\setlength{\baselineskip}{1\baselineskip}
			\putbib[reference]
		}
	\end{bibunit}

	\clearpage
	\begin{bibunit}
		\appendix
		\section*{Appendix}

        \section{Additional Lemmas}
\begin{lemma}\label{lem: overall}
	Under Assumptions~\ref{as: latent randomization}--\ref{as: positivity},
	\begin{align*}
		\mathbb{E}[\varphi(Y(1))\mid L]=&\dfrac{\mathbb{E}[A\varphi(Y)\mid Z=1,L]-\mathbb{E}[A\varphi(Y)\mid Z=0,L]}{\kappa^o(L)}\\
		=&\mathbb{E}\left[\dfrac{2Z-1}{f^o(Z\mid L)}\dfrac{A}{\kappa^o(L)}\varphi(Y)\middle|L\right],\\
		\mathbb{E}[\varphi(Y(0))\mid L]=&\dfrac{\mathbb{E}[(A-1)\varphi(Y)\mid Z=1,L]-\mathbb{E}[(A-1)\varphi(Y)\mid Z=0,L]}{\kappa^o(L)}\\
		=&\mathbb{E}\left[\dfrac{2Z-1}{f^o(Z\mid L)}\dfrac{A-1}{\kappa^o(L)}\varphi(Y)\middle|L\right].
	\end{align*}
\end{lemma}

\begin{lemma}\label{lem: complier}
	Under Assumptions~\ref{as: latent randomization}--\ref{as: consistency}, and~\ref{as: positivity 2},
	\begin{align*}
		&\mathbb{E}[\varphi(Y(1))(I\{A(1)>A(0)\}-I\{A(1)<A(0)\})]\\
		=&\mathbb{E}[\mathbb{E}[A\varphi(Y)\mid Z=1,L]-\mathbb{E}[A\varphi(Y)\mid Z=0,L]]\\
		=&\mathbb{E}\left[\dfrac{2Z-1}{f^o(Z\mid L)}A\varphi(Y)\right],\\
		&\mathbb{E}[\varphi(Y(0))(I\{A(1)>A(0)\}-I\{A(1)<A(0)\})]\\
		=&\mathbb{E}[\mathbb{E}[(A-1)\varphi(Y)\mid Z=1,L]-\mathbb{E}[(A-1)\varphi(Y)\mid Z=0,L]]\\
		=&\mathbb{E}\left[\dfrac{2Z-1}{f^o(Z\mid L)}(A-1)\varphi(Y)\right].
	\end{align*}
\end{lemma}

\begin{lemma}\label{lem: nudge}
	Under Assumptions~\ref{as: latent randomization}--\ref{as: consistency}, \ref{as: positivity 2}, and~\ref{as: independent compliance type nudge}, 
	%		\begin{align*}
		%			\mathbb{E}[\varphi(Y(a))\mid N=1]=\dfrac{1}{\psi_{den}^o}\mathbb{E}\left[\dfrac{2Z-1}{f^o(Z\mid L)}(A+1-a)\varphi(Y)\right].
		%		\end{align*}
	\begin{align*}
		&\mathbb{E}[\varphi(Y(a))(I\{A(1)>A(0)\} - I\{A(1)<A(0)\})]\\
		=&\mathbb{E}[\varphi(Y(a))I\{N=1\}]
		\cdot\mathbb{E}[I\{C=co\} - I\{C=de\}\mid N=1].
	\end{align*}
\end{lemma}

\begin{lemma}\label{lem: mixed bias property for overall}
	Under Assumptions~\ref{as: latent randomization}--\ref{as: positivity}, for any fixed nuisance function $\alpha$ defined in Equation~\eqref{eq: nuisance function overall}, it holds that
	\begin{align}
		&\mathbb{E}\left[G_{ov}^{aug}(O_1,O_2;\alpha)\right]-\mathbb{E}\left[G_{ov}^{aug}(O_1,O_2;\alpha^o)\right]\notag\\
		=&\mathbb{E}\left[\dfrac{2Z_1-1}{f^o(Z_1\mid  L_1)}\left\{\dfrac{A_1}{\kappa(L_1)}-\dfrac{A_1}{\kappa^o(L_1)}\right\}\dfrac{2Z_2-1}{f^o(Z_2\mid  L_2)}\left\{\dfrac{A_2-1}{\kappa(L_2)}-\dfrac{A_2-1}{\kappa^o(L_2)}\right\}h\{Y_1,Y_2\}\right]\notag\\ 
		&+\mathbb{E}\left[\left\{\dfrac{2Z_1-1}{f(Z_1\mid  L_1)}-\dfrac{2Z_1-1}{f^o(Z_1\mid  L_1)}\right\}\dfrac{A_1}{\kappa(L_1)}\left\{\dfrac{2Z_2-1}{f(Z_2\mid  L_2)}-\dfrac{2Z_2-1}{f^o(Z_2\mid  L_2)}\right\}\dfrac{A_2-1}{\kappa(L_2)}h\{Y_1,Y_2\}\right]\notag\\
		&+\mathbb{E}\left[\left\{1-\dfrac{f^o(Z_1\mid L_1)}{f(Z_1\mid L_1)}\right\}\dfrac{2Z_1-1}{f^o(Z_1\mid L_1)}\dfrac{A_1}{\kappa(L_1)}\dfrac{2Z_2-1}{f^o(Z_2\mid L_2)}\left\{\dfrac{A_2-1}{\kappa^o(L_2)}-\dfrac{A_2-1}{\kappa(L_2)}\right\}h\{Y_1,Y_2\}\right]\notag\\
		&+\mathbb{E}\left[\dfrac{2Z_1-1}{f^o(Z_1\mid L_1)}\left\{\dfrac{A_1}{\kappa^o(L_1)}-\dfrac{A_1}{\kappa(L_1)}\right\}
		\left\{1-\dfrac{f^o(Z_2\mid L_2)}{f(Z_2\mid L_2)}\right\}\dfrac{2Z_2-1}{f^o(Z_2\mid L_2)}\dfrac{A_2-1}{\kappa(L_2)}h\{Y_1,Y_2\}\right]\notag\\
		&+\mathbb{E}\left[\left(1-\dfrac{f^o(L)}{f(L)}\right)\dfrac{\kappa^o(L)}{\kappa(L)}
		\sum_{s=1,2}\{\gamma(s,L)-\gamma^o(s,L)\}\right]\label{eq: mixed bias overall}\\
		&+\mathbb{E}\left[\dfrac{f^o(L)-f(L)}{f(L)(1-f(L))}\sum_{s=1,2}\dfrac{\xi^o(s,L)-\xi(s,L)}{\kappa(L)}\right]\notag\\
		&-\mathbb{E}\left[\dfrac{f^o(L)-f(L)}{f(L)(1-f(L))}
		\dfrac{\sum_{s=1,2}\gamma(s,L)}{\kappa(L)}(\omega^o(L)-\omega(L))\right]\notag\\
		&+\mathbb{E}\left[\left(1-\dfrac{\kappa^o(L)}{\kappa(L)}\right)\sum_{s=1,2}\{\gamma(s,L)-\gamma^o(s,L)\}\right].\notag
	\end{align}
\end{lemma}

%	\begin{proof}[Proof of Theorem~\ref{thm: identification nudge}]

	\begin{lemma}\label{lem: mixed bias property for complier}
		Under Assumptions~\ref{as: latent randomization}--\ref{as: consistency}, and~\ref{as: positivity 2}, for any fixed nuisance function $\beta$ defined in Equation~\eqref{eq: nuisance function complier}, it holds that
		\begin{align}
			&\mathbb{E}\left[G_{num}^{aug}(O_1,O_2;\beta)-G_{num}^{aug}(O_1,O_2;\beta^o)\right]\notag\\
			=&\mathbb{E}\left[\left\{\dfrac{2Z_1-1}{f(Z_1\mid L_1)}-\dfrac{2Z_1-1}{f^o(Z_1\mid L_1)}\right\}A_1\left\{\dfrac{2Z_2-1}{f(Z_2\mid L_2)}-\dfrac{2Z_2-1}{f^o(Z_2\mid L_2)}\right\}(A_2-1)h\{Y_1,Y_2\}\right]\label{eq: mixed bias num}\\
			&+\mathbb{E}\left[\begin{array}{l}
				\left(1-\dfrac{f^o(L_1)}{f(L_1)}\right)\{\mu(1,1,L_1)-\mu^o(1,1,L_1)\}\notag\\
				-\left(1-\dfrac{1-f^o(L_1)}{1-f(L_1)}\right)\{\mu(1,0,L_1)-\mu^o(1,0,L_1)\}
			\end{array}\right]\\
			&+\mathbb{E}\left[\begin{array}{l}
				\left(1-\dfrac{f^o(L_2)}{f(L_2)}\right)\{\mu(2,1,L_2)-\mu^o(2,1,L_2)\}\notag\\
				-\left(1-\dfrac{1-f^o(L_2)}{1-f(L_2)}\right)\{\mu(2,0,L_2)-\mu^o(2,0,L_2)\}
			\end{array}\right].\notag
		\end{align}
		In addition,
		\begin{align}
			&\mathbb{E}\left[G_{den}^{aug}(O;\beta)-G_{den}^{aug}(O;\beta^o)\right]\notag\\
			=&\mathbb{E}\left[\left(1-\dfrac{f^o(L)}{f(L)}\right)\{\pi(1,L)-\pi^o(1,L)\}-\left(1-\dfrac{1-f^o(L)}{1-f(L)}\right)\{\pi(0,L)-\pi^o(0,L)\}\right].\label{eq: mixed bias den}
		\end{align}
	\end{lemma}

	\section{Proof of Theorems}
	\subsection{Proof of Theorem~\ref{thm: identification overall}}
	% \begin{proof}[Proof of Theorem~\ref{thm: identification overall}]
		By the definition of $G_{ov}^{ipw}(O_1,O_2;f^o,\kappa^o)$,
		\begin{align}
			&\mathbb{E}\left[G_{ov}^{ipw}(O_1,O_2;f^o,\kappa^o)\mid  O_1\right]\notag\\=&\mathbb{E}\left[
			\dfrac{2Z_1-1}{f^o(Z_1\mid  L_1)}\dfrac{A_1}{\kappa^o(L_1)}\dfrac{2Z_2-1}{f^o(Z_2\mid  L_2)}\dfrac{A_2-1}{\kappa^o(L_2)}h\{Y_1,Y_2\}\middle|    O_1
			\right]\notag\\
			=&\dfrac{2Z_1-1}{f^o(Z_1\mid  L_1)}\dfrac{A_1}{\kappa^o(L_1)}
			\mathbb{E}\left[
			\dfrac{2Z_2-1}{f^o(Z_2\mid  L_2)}\dfrac{A_2-1}{\kappa^o(L_2)}h\{Y_1,Y_2\}\middle|    Y_1
			\right]\notag\\
			%			=&\dfrac{2Z_1-1}{f^o(Z_1\mid  L_1)}\dfrac{A_1}{\kappa^o(L_1)}
			%			\mathbb{E}\left[
			%			h\{Y_1,Y_2(0)\}\middle|    Y_1
			%			\right]\notag\\
			=&\dfrac{2Z_1-1}{f^o(Z_1\mid  L_1)}\dfrac{A_1}{\kappa^o(L_1)}\eta^o(1,Y_1).\label{exp: 3}
		\end{align}
		Equation~\eqref{exp: 3} follows by the definition of $\eta^o(1,Y_1)$ and the fact that $Y_1$ is independent of $O_2$. Next, we show that $\eta^o(1,t)=\mathbb{E}[h\{t,Y(0)\}]$. By Lemma~\ref{lem: overall}, it holds that
		\begin{align}
			&\mathbb{E}[h\{t,Y_2(0)\}\mid  L_2]\notag\\
			=&\dfrac{\mathbb{E}[(A_2-1)h\{t,Y_2\}\mid Z_2=1,L_2] - \mathbb{E}[(A_2-1)h\{t,Y_2\}\mid Z_2=0,L_2]}{\kappa^o(L_2)}\notag\\
			=&\mathbb{E}\left[\dfrac{2Z_2-1}{f^o(Z_2\mid  L_2)}\dfrac{A_2-1}{\kappa^o(L_2)}h\{t,Y_2\}\middle|L_2\right].\notag%\label{exp: 4}
		\end{align}
		Now we can integrate \(L_2\) out and use the independent structure among $O_1$ and $O_2$ to get
		\begin{align*}
			\mathbb{E}\left[h\{t,Y_2(0)\}\right]
			=\mathbb{E}\left[h\{Y_1,Y_2(0)\}\middle|Y_1=t\right]
			=\mathbb{E}\left[\dfrac{2Z_2-1}{f^o(Z_2\mid  L_2)}\dfrac{A_2-1}{\kappa^o(L_2)}h\{t,Y_2\}\right].
		\end{align*}
		Similarly, we can verify that $\eta^o(2,t)=\mathbb{E}[h\{Y(1),t\}]$.
		Next, we show that $\gamma^o(1,L_1)=\mathbb{E}[h\{Y_1(1),Y_2(0)\}\mid L_1]$ as follows. We take expectation conditional on $L_1$ in Equation~\eqref{exp: 3} to deduce that
		\begin{align}
			\gamma^o(1,L_1)=&\mathbb{E}\left[\dfrac{2Z_1-1}{f^o(Z_1\mid  L_1)}\dfrac{A_1}{\kappa^o(L_1)}\eta^o(1,Y_1)\middle|L_1\right]\notag\\
			=&\mathbb{E}\left[\eta^o(1,Y_1(1))\middle| L_1\right]\label{exp: 5}\\
			=&\mathbb{E}\left[\mathbb{E}\left[h\{Y_1(1),Y_2(0)\}\middle|Y_1(1),L_1\right]\middle| L_1\right]\label{exp: 6}\\
			=&\mathbb{E}\left[h\{Y_1(1),Y_2(0)\}\middle| L_1\right].\notag
		\end{align}
		Equation~\eqref{exp: 5} follows by Lemma~\ref{lem: overall}.
		Equation~\eqref{exp: 6} follows by $\eta^o(1,t)=\mathbb{E}[h\{t,Y(0)\}]$. Similarly, we can verify that 
		$\gamma^o(2,L_2)=\mathbb{E}\left[h\{Y_1(1),Y_2(0)\}\middle| L_2\right].$
		Combining these results, we know
		\begin{align}
			&\mathbb{E}[G_{ov}^{ipw}(O_1,O_2;f^o,\kappa^o)]=\mathbb{E}\left[\mathbb{E}[G_{ov}^{ipw}(O_1,O_2;f^o,\kappa^o)\mid  O_1]\right]\label{exp: 7}\\
			=&\mathbb{E}\left[\dfrac{2Z_1-1}{f^o(Z_1\mid  L_1)}\dfrac{A_1}{\kappa^o(L_1)}\eta^o(1,Y_1)\right] 
			=\mathbb{E}\left[h\{Y_1(1),Y_2(0)\}\right].\label{exp: 8}
		\end{align}
		Equation~\eqref{exp: 7} follows by taking expectation in Equation~\eqref{exp: 3}.
		Equation~\eqref{exp: 8} follows by taking expectation in Equation~\eqref{exp: 5}.
		% \end{proof}

	\subsection{Proof of Theorem~\ref{thm: identification complier}}
	% \begin{proof}[Proof of Theorem~\ref{thm: identification complier}]
		From Assumption~\ref{as: monotonicity}, $I\{A(1)<A(0)\}=0$ almost surely. By Lemma~\ref{lem: complier}, we know that
		\begin{align*}
			\lambda^o(1,t)=&\mathbb{E}\left[\dfrac{2Z_2-1}{f^o(Z_2\mid L_2)}(A_2-1)h\{t,Y_2\}\right]=\mathbb{E}\left[h\{t,Y_2(0)\}I\{A_2(1)>A_2(0)\}\right],\\
			\lambda^o(1,Y_1)=&\mathbb{E}\left[\dfrac{2Z_2-1}{f^o(Z_2\mid L_2)}(A_2-1)h\{Y_1,Y_2\}\middle|Y_1\right]=\mathbb{E}\left[h\{Y_1,Y_2(0)\}I\{A_2(1)>A_2(0)\}\middle|Y_1 \right],\\
			\psi_{den}^o=&\mathbb{E}\left[\pi^o(1,L)-\pi^o(0,L)\right]=\mathbb{E}[I\{A(1)>A(0)\}].
		\end{align*}
		%		By the definition, $\lambda^o(1,t)=\mathbb{E}\left[h\{t,Y_2(0)\}I\{A(1)>A(0)\}\right]$. 
		The proof of $\lambda^o(2,t)=\mathbb{E}\left[h\{Y_1(1),t\}I\{A_1(1)>A_1(0)\}\right]$ is similar.
		Applying Lemma~\ref{lem: complier} again, we know that
		\begin{align}
			&\mathbb{E}\left[\lambda^o(1,Y_1(1))I\{A_1(1)>A_1(0)\}\right]\notag\\=&\mathbb{E}\left[
			\dfrac{2Z_1-1}{f^o(Z_1\mid L_1)}A_1\lambda^o(1,Y_1)\right]\notag\\
			=&\mathbb{E}\left[
			\dfrac{2Z_1-1}{f^o(Z_1\mid L_1)}A_1\mathbb{E}\left[\dfrac{2Z_2-1}{f^o(Z_2\mid L_2)}(A_2-1)h\{Y_1,Y_2\}\middle|    Y_1\right]\right]\notag\\
			=&\mathbb{E}\left[
			\dfrac{2Z_1-1}{f^o(Z_1\mid L_1)}A_1\dfrac{2Z_2-1}{f^o(Z_2\mid L_2)}(A_2-1)h\{Y_1,Y_2\}\right].\label{exp: 9}
		\end{align}
		Equation~\eqref{exp: 9} follows from the independence structure between $O_1$ and $O_2$.
		The left side of the above equation also equals
		\begin{align}
			&\mathbb{E}\left[\lambda^o(1,Y_1(1))I\{A_1(1)>A_1(0)\}\right]\notag\\
			=&\mathbb{E}\left[\mathbb{E}\left[h\{Y_1(1),Y_2(0)\}I\{A_2(1)>A_2(0)\}\middle|    Y_1(1) \right]I\{A_1(1)>A_1(0)\}\right]\notag\\
			=&\mathbb{E}\left[h\{Y_1(1),Y_2(0)\}I\{A_2(1)>A_2(0)\}I\{A_1(1)>A_1(0)\}\right].\label{exp: 10}
		\end{align}
		Equation~\eqref{exp: 10} follows from the independence structure between $O_1$ and $O_2$.
		In summary, we know that
		\begin{align*}
			&\mathbb{E}[G_{num}^{ipw}(O_1,O_2;f^o)]
			\\=&\mathbb{E}\left[
			\dfrac{2Z_1-1}{f^o(Z_1\mid L_1)}A_1\dfrac{2Z_2-1}{f^o(Z_2\mid L_2)}(A_2-1)h\{Y_1,Y_2\}\right]
			\\=&\mathbb{E}\left[h\{Y_1(1),Y_2(0)\}I\{A_2(1)>A_2(0)\}I\{A_1(1)>A_1(0)\}\right]\\
			=&\mathbb{E}\left[h\{Y_1(1),Y_2(0)\}\middle|   A_2(1)>A_2(0), A_1(1)>A_1(0)\right]
			\cdot \Pr(A(1)>A(0))^2\\
			=&\psi_{co}^o\cdot (\psi_{den}^o)^2.
		\end{align*}
		% \end{proof}
	
	\subsection{Proof of Theorem~\ref{thm: identification nudge}}
	% \begin{proof}[Proof of Theorem~\ref{thm: identification nudge}:]
		From Lemmas~\ref{lem: complier} and~\ref{lem: nudge}, we can deduce that
		\begin{align*}
			\mathbb{E}[\varphi(Y(a)) \mid  N = 1] 
			= \frac{1}{\psi_{den}^o} \, \mathbb{E}\left[ \frac{2Z - 1}{f^o(Z \mid L)} (A +a- 1) \varphi(Y) \right].
		\end{align*}
		The remaining steps follow analogously to the proof of Theorem~\ref{thm: identification complier} and are omitted for brevity.
		% \end{proof}
	
	\subsection{Proof of Theorem~\ref{thm: EIF overall}}
	% \begin{proof}[Proof of Theorem~\ref{thm: EIF overall}]
		For any pathwise differentiable parameterization $p_\theta(O)$, we denote \(s(O):=\nabla_{\theta}\log p_\theta(O)\eval_{\theta=0}\) as the score function, $\mathbb{E}_\theta$ as taking expectation with respect to $p_\theta(O)$, and 
		\begin{align*}
			&f(Z\mid L;\theta):=Z\mathbb{E}_\theta[Z\mid L] + (1-Z)(1-\mathbb{E}_\theta[Z\mid L]),
			\\&\kappa(L;\theta):=\mathbb{E}_\theta[A\mid Z=1,L] - \mathbb{E}_\theta[A\mid Z=0,L],
			\\&\psi_{ov,\theta}:=\mathbb{E}_\theta\left[
			\dfrac{2Z_1-1}{f(Z_1\mid  L_1;\theta)}\dfrac{A_1}{\kappa(L_1;\theta)}\dfrac{2Z_2-1}{f(Z_2\mid  L_2;\theta)}\dfrac{A_2-1}{\kappa(L_2;\theta)}h\{Y_1,Y_2\}
			\right].
		\end{align*} 
		According to the semiparametric theory in Chapter~25 in \citet{vandervaart1998asymptotic}, we want to find an influence function $\varphi_{ov}(O)$ with zero mean such that
		\begin{equation*}
			\nabla_\theta\psi_{ov,\theta}\eval_{\theta=0}=\mathbb{E}[\varphi_{ov}(O)s(O)].
		\end{equation*}
		By the chain rule, we can calculate
		\begin{align*}
			\nabla_\theta\psi_{ov,\theta}\eval_{\theta=0}=&\nabla_\theta
			\mathbb{E}_\theta\left[
			\dfrac{2Z_1-1}{f(Z_1\mid  L_1;\theta)}\dfrac{A_1}{\kappa(L_1;\theta)}\dfrac{2Z_2-1}{f(Z_2\mid  L_2;\theta)}\dfrac{A_2-1}{\kappa(L_2;\theta)}h\{Y_1,Y_2\}
			\right]\eval_{\theta=0}\\
			=&\nabla_\theta\mathbb{E}_\theta\left[
			\dfrac{2Z_1-1}{f^o(Z_1\mid  L_1)}\dfrac{A_1}{\kappa^o(L_1)}\dfrac{2Z_2-1}{f^o(Z_2\mid  L_2)}\dfrac{A_2-1}{\kappa^o(L_2)}h\{Y_1,Y_2\}\right]\eval_{\theta=0}\\
			&+\mathbb{E}\left[\nabla_\theta
			\dfrac{2Z_1-1}{f(Z_1\mid  L_1;\theta)}\eval_{\theta=0}\dfrac{A_1}{\kappa^o(L_1)}\dfrac{2Z_2-1}{f^o(Z_2\mid  L_2)}\dfrac{A_2-1}{\kappa^o(L_2)}h\{Y_1,Y_2\}
			\right]\\
			&+\mathbb{E}\left[
			\dfrac{2Z_1-1}{f^o(Z_1\mid  L_1)}\nabla_\theta\dfrac{A_1}{\kappa(L_1;\theta)}\eval_{\theta=0}\dfrac{2Z_2-1}{f^o(Z_2\mid  L_2)}\dfrac{A_2-1}{\kappa^o(L_2)}h\{Y_1,Y_2\}
			\right]\\
			&+\mathbb{E}\left[
			\dfrac{2Z_1-1}{f^o(Z_1\mid  L_1)}\dfrac{A_1}{\kappa^o(L_1)}\nabla_\theta\dfrac{2Z_2-1}{f(Z_2\mid  L_2;\theta)}\eval_{\theta=0}\dfrac{A_2-1}{\kappa^o(L_2)}h\{Y_1,Y_2\}
			\right]\\
			&+\mathbb{E}\left[
			\dfrac{2Z_1-1}{f^o(Z_1\mid  L_1)}\dfrac{A_1}{\kappa^o(L_1)}\dfrac{2Z_2-1}{f^o(Z_2\mid  L_2)}\nabla_\theta\dfrac{A_2-1}{\kappa(L_2;\theta)}\eval_{\theta=0}h\{Y_1,Y_2\}
			\right]\\
			=:&Q_{11}+Q_{12}+Q_{13}+Q_{14}+Q_{15}.
		\end{align*}
		By the asymptotic theory of \(U\)-statistics in \citet{hoeffding1948class}, it holds that
		\begin{align*}
			Q_{11}=&\nabla_\theta\mathbb{E}_\theta\left[
			G_{ov}^{ipw}(O_1,O_2;f^o,\kappa^o)\right]\eval_{\theta=0}\\
			=&\mathbb{E}\left[
			G_{ov}^{ipw}(O_1,O_2;f^o,\kappa^o)\{s(O_1)+s(O_2)\}
			\right]\\
			=&\mathbb{E}\left[\left(\dfrac{2Z-1}{f^o(Z\mid  L)}\dfrac{A}{\kappa^o(L)}\eta^o(1,Y)
			+\dfrac{2Z-1}{f^o(Z\mid  L)}\dfrac{A-1}{\kappa^o(L)}\eta^o(2,Y)-2\psi_{ov}^o \right)s(O)\right].
		\end{align*}
		Next, we deduce that
		\begin{align*}
			Q_{12}=&\mathbb{E}\left[\begin{matrix}
				\left(\dfrac{Z_1}{f^o(L_1)}\mathbb{E}\left[\dfrac{f^o(L_1)-Z_1}{f^o(L_1)}s(O_1)\middle|    L_1\right]+\dfrac{1-Z_1}{1-f^o(L_1)}\mathbb{E}\left[\dfrac{f^o(L_1)-Z_1}{1-f^o(L_1)}s(O_1)\middle|    L_1\right]\right)\\
				\cdot \dfrac{A_1}{\kappa^o(L_1)}\dfrac{2Z_2-1}{f^o(Z_2\mid  L_2)}\dfrac{A_2-1}{\kappa^o(L_2)}h\{Y_1,Y_2\}
			\end{matrix}\right]\\
			=&\mathbb{E}\left[
			\dfrac{f^o(L_1)-Z_1}{f^o(L_1)}s(O_1)
			\mathbb{E}\left[\dfrac{Z_1}{f^o(L_1)}\dfrac{A_1}{\kappa^o(L_1)}\dfrac{2Z_2-1}{f^o(Z_2\mid  L_2)}\dfrac{A_2-1}{\kappa^o(L_2)}h\{Y_1,Y_2\}\middle|    L_1\right]
			\right]\\
			&+\mathbb{E}\left[
			\dfrac{f^o(L_1)-Z_1}{1-f^o(L_1)}s(O_1)
			\mathbb{E}\left[\dfrac{1-Z_1}{1-f^o(L_1)}\dfrac{A_1}{\kappa^o(L_1)}\dfrac{2Z_2-1}{f^o(Z_2\mid  L_2)}\dfrac{A_2-1}{\kappa^o(L_2)}h\{Y_1,Y_2\}\middle|    L_1\right]
			\right]\\
			=&\mathbb{E}\left[
			\dfrac{f^o(L_1)-Z_1}{f^o(L_1)}s(O_1)
			\mathbb{E}\left[\dfrac{Z_1}{f^o(L_1)}\dfrac{A_1}{\kappa^o(L_1)}\eta^o(1,Y_1)\middle|    L_1\right]
			\right]\\
			&+\mathbb{E}\left[
			\dfrac{f^o(L_1)-Z_1}{1-f^o(L_1)}s(O_1)
			\mathbb{E}\left[\dfrac{1-Z_1}{1-f^o(L_1)}\dfrac{A_1}{\kappa^o(L_1)}\eta^o(1,Y_1)\middle|    L_1\right]
			\right]\\
			=&\mathbb{E}\left[
			\dfrac{f^o(L_1)-Z_1}{f^o(L_1)}s(O_1)
			\mathbb{E}\left[\dfrac{A_1}{\kappa^o(L_1)}\eta^o(1,Y_1)\middle| Z_1=1,L_1\right]
			\right]\\
			&+\mathbb{E}\left[
			\dfrac{f^o(L_1)-Z_1}{1-f^o(L_1)}s(O_1)
			\mathbb{E}\left[\dfrac{A_1}{\kappa^o(L_1)}\eta^o(1,Y_1)\middle| Z_1=0,L_1\right]
			\right]\\
			=&\mathbb{E}\left[
			\dfrac{f^o(L_1)-Z_1}{f^o(L_1)}s(O_1)
			\left\{\gamma^o(1,L_1) + \dfrac{\xi^o(1,L_1)}{\kappa^o(L_1)}\right\}
			\right]
			+\mathbb{E}\left[
			\dfrac{f^o(L_1)-Z_1}{1-f^o(L_1)}s(O_1)
			\dfrac{\xi^o(1,L_1)}{\kappa^o(L_1)}
			\right]\\
			=&\mathbb{E}\left[
			\left(1-\dfrac{Z_1}{f^o(L_1)}\right)
			\gamma^o(1,L_1)s(O_1)
			\right]
			-\mathbb{E}\left[
			\dfrac{2Z_1-1}{f^o(Z_1\mid L_1)}
			\dfrac{\xi^o(1,L_1)}{\kappa^o(L_1)}s(O_1)
			\right]\\
			=&\mathbb{E}\left[
			\left\{\left(1-\dfrac{Z}{f^o(L)}\right)
			\gamma^o(1,L)-
			\dfrac{2Z-1}{f^o(Z\mid L)}
			\dfrac{\xi^o(1,L)}{\kappa^o(L)}\right\}s(O)
			\right].\\
			Q_{13}=&\mathbb{E}\left[\dfrac{\gamma^o(1,L)}{\kappa^o(L)}\left\{\dfrac{Z}{f^o(L)}\kappa^o(L)-\dfrac{2Z-1}{f^o(Z\mid L)}(A-\omega^o(L))\right\}s(O)\right].
		\end{align*}
		Then we can deduce that
		\begin{align*}
			Q_{12}+Q_{13}=\mathbb{E}\left[
			\left\{\left(1-\dfrac{2Z-1}{f^o(Z\mid  L)}\dfrac{A-\omega^o(L)}{\kappa^o(L)}\right)
			\gamma^o(1,L)-
			\dfrac{2Z-1}{f^o(Z\mid L)}
			\dfrac{\xi^o(1,L)}{\kappa^o(L)}\right\}s(O)
			\right].
		\end{align*}
		Similarly, we can deduce that
		\begin{align*}
			Q_{14}+Q_{15}=\mathbb{E}\left[
			\left\{\left(1-\dfrac{2Z-1}{f^o(Z\mid  L)}\dfrac{A-\omega^o(L)}{\kappa^o(L)}\right)
			\gamma^o(2,L)-
			\dfrac{2Z-1}{f^o(Z\mid L)}
			\dfrac{\xi^o(2,L)}{\kappa^o(L)}\right\}s(O)
			\right].
		\end{align*}
		Combining these quantities together, we know that
		\begin{align*}
			&\nabla_\theta\psi_{ov,\theta}\eval_{\theta=0}\\*
		=&\mathbb{E}\left[\left\{
			\begin{array}{l}
				\dfrac{2Z-1}{f^o(Z\mid  L)}\dfrac{A}{\kappa^o(L)}\eta^o(1,Y)
				+\dfrac{2Z-1}{f^o(Z\mid  L)}\dfrac{A-1}{\kappa^o(L)}\eta^o(2,Y)-2\psi_{ov}^o\notag
				\\+\left(1-\dfrac{2Z-1}{f^o(Z\mid  L)}\dfrac{A-\omega^o(L)}{\kappa^o(L)}\right)
				\gamma^o(1,L)-
				\dfrac{2Z-1}{f^o(Z\mid L)}
				\dfrac{\xi^o(1,L)}{\kappa^o(L)}
				\\+\left(1-\dfrac{2Z-1}{f^o(Z\mid  L)}\dfrac{A-\omega^o(L)}{\kappa^o(L)}\right)
				\gamma^o(2,L)-
				\dfrac{2Z-1}{f^o(Z\mid L)}
				\dfrac{\xi^o(2,L)}{\kappa^o(L)}
			\end{array}
			\right\}s(O)\right].
		\end{align*}
		The closed tangent space of this model is $L_2^0(P):=\{s:\mathbb E[s(O)]=0,\ \mathbb E[s(O)^2]<\infty\}$, since bounded mean-zero scores generate local submodels and are dense in this space. Hence the mean-zero gradient derived above is the EIF, completing the proof of Theorem~\ref{thm: EIF overall}.
		% \end{proof}

	\subsection{Proof of Theorem~\ref{thm: EIF complier}}
	For any pathwise differentiable parameterization $p_\theta(O)$, we denote
	\begin{align*}
		&\psi_{den,\theta}:=\mathbb{E}_{\theta}\left[\dfrac{2Z-1}{f(Z\mid L;\theta)}A\right],\\
		&\psi_{co,\theta}:=\dfrac{1}{\psi_{den,\theta}^{2}}\mathbb{E}_{\theta}\left[\dfrac{(2Z_1-1)A_1}{f(Z_1\mid L_1;\theta)}\cdot\dfrac{(2Z_2-1)(A_2-1)}{f(Z_2\mid L_2;\theta)}h\{Y_1,Y_2\}\right].
	\end{align*} 
	We want to find an influence function $\varphi_{co}(O)$ with zero mean such that
	\begin{equation*}
		\nabla_\theta\psi_{co,\theta}\eval_{\theta=0}=\mathbb{E}[\varphi_{co}(O)s(O)].
	\end{equation*}
	Now we calculate
	\begin{align*}
		\nabla_\theta\psi_{co,\theta}\eval_{\theta=0}
		=&\nabla_\theta \dfrac{1}{\psi_{den,\theta}^2}
		\mathbb{E}_\theta\left[\dfrac{(2Z_1-1)A_1}{f(Z_1\mid L_1;\theta)}\cdot\dfrac{(2Z_2-1)(A_2-1)}{f(Z_2\mid L_2;\theta)}h\{Y_1,Y_2\}\right]\eval_{\theta=0}\\
		=&\nabla_\theta \dfrac{1}{\psi_{den,\theta}^2}\eval_{\theta=0}
		\mathbb{E}\left[\dfrac{(2Z_1-1)A_1}{f^o(Z_1\mid L_1)}\cdot\dfrac{(2Z_2-1)(A_2-1)}{f^o(Z_2\mid L_2)}h\{Y_1,Y_2\}\right]\\
		&+\dfrac{1}{(\psi_{den}^o)^2}\nabla_\theta\mathbb{E}_\theta\left[\dfrac{(2Z_1-1)A_1}{f^o(Z_1\mid L_1)}\cdot\dfrac{(2Z_2-1)(A_2-1)}{f^o(Z_2\mid L_2)}h\{Y_1,Y_2\}\right]\eval_{\theta=0}\\
		&+\dfrac{1}{(\psi_{den}^o)^2}\mathbb{E}\left[\nabla_\theta\dfrac{(2Z_1-1)A_1}{f(Z_1\mid L_1;\theta)}\eval_{\theta=0}\cdot\dfrac{(2Z_2-1)(A_2-1)}{f^o(Z_2\mid L_2)}h\{Y_1,Y_2\}\right]\\
		&+\dfrac{1}{(\psi_{den}^o)^2}\mathbb{E}\left[\dfrac{(2Z_1-1)A_1}{f^o(Z_1\mid L_1)}\cdot\nabla_\theta\dfrac{(2Z_2-1)(A_2-1)}{f(Z_2\mid L_2;\theta)}\eval_{\theta=0}h\{Y_1,Y_2\}\right]\\
		=:&Q_{21}+Q_{22}+Q_{23}+Q_{24}.
	\end{align*}
	Now we calculate $Q_{21},Q_{22},Q_{23},Q_{24}$, respectively.
	\begin{align*}
		&Q_{21}\\*
			=&-\dfrac{2\psi_{co}^o }{\psi_{den}^o}\cdot\nabla_\theta\psi_{den,\theta} \eval_{\theta=0}
		=-\dfrac{2\psi_{co}^o }{\psi_{den}^o}\cdot
		\nabla_\theta\mathbb{E}_\theta\left[\dfrac{2Z-1}{f(Z\mid L;\theta)}A\right]\eval_{\theta=0}\\
		=&-\dfrac{2\psi_{co}^o }{\psi_{den}^o}\cdot
		\mathbb{E}\left[\left(\dfrac{2Z-1}{f^o(Z\mid L)}A-\psi_{den}^o\right)s(O)\right]\\
		&-\dfrac{2\psi_{co}^o }{\psi_{den}^o}\cdot
		\mathbb{E}\left[
		-\left\{\begin{matrix}
			\dfrac{Z}{f^o(L)}\mathbb E\left[\dfrac{Z-f^o(L)}{f^o(L)}s(O)\middle|  L\right]\\
			+\dfrac{1-Z}{1-f^o(L)}\mathbb E\left[\dfrac{Z-f^o(L)}{1-f^o(L)}s(O)\middle|  L\right]
		\end{matrix}\right\}A\right]\\
		=&-\dfrac{2\psi_{co}^o }{\psi_{den}^o}\cdot
		\mathbb{E}\left[\left(\dfrac{2Z-1}{f^o(Z\mid L)}A-\psi_{den}^o\right)s(O)\right]\\
		&-\dfrac{2\psi_{co}^o }{\psi_{den}^o}\cdot
		\mathbb{E}\left[
		-\left\{\begin{matrix}
			\mathbb{E}[A\mid Z=1,L]\dfrac{Z-f^o(L)}{f^o(L)}s(O)\\
			+\mathbb{E}[A\mid Z=0,L]\dfrac{Z-f^o(L)}{1-f^o(L)}s(O)
		\end{matrix}\right\}\right]\\
		=&-\dfrac{2\psi_{co}^o }{\psi_{den}^o}\cdot
		\mathbb{E}\left[\left(\dfrac{2Z-1}{f^o(Z\mid L)}A-\pi^o(1,L)\dfrac{Z-f^o(L)}{f^o(L)}
		-\pi^o(0,L)\dfrac{Z-f^o(L)}{1-f^o(L)}-\psi_{den}^o\right)s(O)\right].
	\end{align*}
	Next, we calculate
	\begin{align*}
		Q_{22}=&\mathbb{E}\left[\left\{\dfrac{1}{(\psi_{den}^o)^2}\dfrac{(2Z-1)A}{f^o(Z\mid L)}\lambda^o(1,Y)
		+\dfrac{1}{(\psi_{den}^o)^2}\dfrac{(2Z-1)(A-1)}{f^o(Z\mid L)}\lambda^o(2,Y)-2\psi_{co}^o \right\}s(O)\right].
	\end{align*}
	
	\begin{align*}
		&Q_{23}\\*
			=&\dfrac{1}{(\psi_{den}^o)^2}\mathbb{E}\left[\begin{aligned}&\nabla_\theta\left\{\dfrac{Z_1}{f(L_1;\theta)}-\dfrac{1-Z_1}{1-f(L_1;\theta)}\right\}\eval_{\theta=0}A_1\\&\quad\cdot\dfrac{(2Z_2-1)(A_2-1)}{f^o(Z_2\mid L_2)}h\{Y_1,Y_2\}\end{aligned}\right]\\
		=&\dfrac{1}{(\psi_{den}^o)^2}\mathbb{E}\left[\begin{aligned}&-\left\{\begin{matrix}
			\dfrac{Z_1}{f^o(L_1)}\mathbb E\left[\dfrac{Z_1-f^o(L_1)}{f^o(L_1)}s(O_1)\middle|  L_1\right]\\
			+\dfrac{1-Z_1}{1-f^o(L_1)}\mathbb E\left[\dfrac{Z_1-f^o(L_1)}{1-f^o(L_1)}s(O_1)\middle|  L_1\right]
		\end{matrix}\right\}A_1\\&\quad\cdot\dfrac{(2Z_2-1)(A_2-1)}{f^o(Z_2\mid L_2)}h\{Y_1,Y_2\}\end{aligned}\right]\\
		=&-\dfrac{1}{(\psi_{den}^o)^2}\mathbb{E}\left[\dfrac{Z_1-f^o(L_1)}{f^o(L_1)}s(O_1)\mathbb{E}\left[
		\dfrac{(2Z_2-1)(A_2-1)}{f^o(Z_2\mid L_2)}A_1h\{Y_1,Y_2\}
		\middle|  Z_1=1,L_1\right]\right]\\
		&-\dfrac{1}{(\psi_{den}^o)^2}\mathbb{E}\left[\dfrac{Z_1-f^o(L_1)}{1-f^o(L_1)}s(O_1)\mathbb{E}\left[
		\dfrac{(2Z_2-1)(A_2-1)}{f^o(Z_2\mid L_2)}A_1h\{Y_1,Y_2\}
		\middle|  Z_1=0,L_1\right]\right]\\
		=&-\dfrac{1}{(\psi_{den}^o)^2}\mathbb{E}\left[\dfrac{Z_1-f^o(L_1)}{f^o(L_1)}s(O_1)\mathbb{E}\left[
		A_1h\{Y_1,Y_2(0)\}I\{A_2(1)>A_2(0)\}
		\middle|  Z_1=1,L_1\right]\right]\\
		&-\dfrac{1}{(\psi_{den}^o)^2}\mathbb{E}\left[\dfrac{Z_1-f^o(L_1)}{1-f^o(L_1)}s(O_1)\mathbb{E}\left[
		A_1h\{Y_1,Y_2(0)\}I\{A_2(1)>A_2(0)\}
		\middle|  Z_1=0,L_1\right]\right]\\
		=&-\dfrac{1}{(\psi_{den}^o)^2}\mathbb{E}\left[\dfrac{Z_1-f^o(L_1)}{f^o(L_1)}s(O_1)\mathbb{E}\left[
		A_1\lambda^o(1,Y_1)
		\middle|  Z_1=1,L_1\right]\right]\\
		&-\dfrac{1}{(\psi_{den}^o)^2}\mathbb{E}\left[\dfrac{Z_1-f^o(L_1)}{1-f^o(L_1)}s(O_1)\mathbb{E}\left[
		A_1\lambda^o(1,Y_1)
		\middle|  Z_1=0,L_1\right]\right]\\
		=&-\dfrac{1}{(\psi_{den}^o)^2}\mathbb{E}\left[\left\{\begin{aligned}&\dfrac{Z_1-f^o(L_1)}{f^o(L_1)}\mu^o(1,1,L_1)\\&+\dfrac{Z_1-f^o(L_1)}{1-f^o(L_1)}\mu^o(1,0,L_1)\end{aligned}\right\}s(O_1)\right]\\
		=&-\dfrac{1}{(\psi_{den}^o)^2}\mathbb{E}\left[\left\{\dfrac{Z-f^o(L)}{f^o(L)}\mu^o(1,1,L)+\dfrac{Z-f^o(L)}{1-f^o(L)}\mu^o(1,0,L)\right\}s(O)\right].
	\end{align*}
	Similarly, we can verify that
	\begin{align*}
		Q_{24}=&-\dfrac{1}{(\psi_{den}^o)^2}\mathbb{E}\left[\left\{\dfrac{Z-f^o(L)}{f^o(L)}\mu^o(2,1,L)+\dfrac{Z-f^o(L)}{1-f^o(L)}\mu^o(2,0,L)\right\}s(O)\right].
	\end{align*}
	Now we can combine these four quantities together to get
	\begin{align*}
		&\nabla_\theta\psi_{co,\theta}\eval_{\theta=0}\\*
		=&\mathbb{E}\left[
		-\dfrac{2\psi_{co}^o }{\psi_{den}^o}\cdot\left(\dfrac{2Z-1}{f^o(Z\mid L)}A-\pi^o(1,L)\dfrac{Z-f^o(L)}{f^o(L)}
		-\pi^o(0,L)\dfrac{Z-f^o(L)}{1-f^o(L)}\right)s(O)
		\right]\\
		&+\mathbb{E}\left[\left\{\dfrac{1}{(\psi_{den}^o)^2}\dfrac{(2Z-1)A}{f^o(Z\mid L)}\lambda^o(1,Y)
		+\dfrac{1}{(\psi_{den}^o)^2}\dfrac{(2Z-1)(A-1)}{f^o(Z\mid L)}\lambda^o(2,Y)\right\}s(O)\right]\\
		&-\dfrac{1}{(\psi_{den}^o)^2}\mathbb{E}\left[\left\{\dfrac{Z-f^o(L)}{f^o(L)}\mu^o(1,1,L)+\dfrac{Z-f^o(L)}{1-f^o(L)}\mu^o(1,0,L)\right\}s(O)\right]\\
		&-\dfrac{1}{(\psi_{den}^o)^2}\mathbb{E}\left[\left\{\dfrac{Z-f^o(L)}{f^o(L)}\mu^o(2,1,L)+\dfrac{Z-f^o(L)}{1-f^o(L)}\mu^o(2,0,L)\right\}s(O)\right].
	\end{align*}
	The efficient influence function for $\psi_{co}^o $ is given by
	\begin{align*}
		\varphi_{co}(O)
		=&\dfrac{1}{(\psi_{den}^o)^2}\dfrac{(2Z-1)A}{f^o(Z\mid L)}\lambda^o(1,Y)
		+\dfrac{1}{(\psi_{den}^o)^2}\dfrac{(2Z-1)(A-1)}{f^o(Z\mid L)}\lambda^o(2,Y)\\
		&-\dfrac{2}{\psi_{den}^o}\cdot\left\{\dfrac{2Z-1}{f^o(Z\mid L)}A-\pi^o(1,L)\dfrac{Z-f^o(L)}{f^o(L)}
		-\pi^o(0,L)\dfrac{Z-f^o(L)}{1-f^o(L)}\right\}\psi_{co}^o \\
		&-\dfrac{1}{(\psi_{den}^o)^2}\left\{\dfrac{Z-f^o(L)}{f^o(L)}\mu^o(1,1,L)\mathbin{+}\dfrac{Z-f^o(L)}{1-f^o(L)}\mu^o(1,0,L)\right\}\\
		&-\dfrac{1}{(\psi_{den}^o)^2}\left\{\dfrac{Z-f^o(L)}{f^o(L)}\mu^o(2,1,L)\mathbin{+}\dfrac{Z-f^o(L)}{1-f^o(L)}\mu^o(2,0,L)\right\}.
	\end{align*}

	\subsection{Proof of Theorem~\ref{thm: asymptotic normality for overall}}
	% \begin{proof}[Proof of Theorem~\ref{thm: asymptotic normality for overall}:]
		We denote $\mathbb E_k[\cdot]$ and $\operatorname{Var}_k(\cdot)$ as expectation and variance over the observations in $I_k$, conditional on the training observations outside $I_k$.
		\begin{align*}
			\hat\psi_{ov}^{(n)}-\psi_{ov}^{o}
			=&\dfrac{1}{K}\sum_{k=1}^K\mathbb{U}_{nk}\left[G_{ov}^{aug}(O_i,O_j;\hat \alpha^{(n,k)})\right]-\psi_{ov}^{o}\\
			=&\dfrac{1}{K}\sum_{k=1}^K\mathbb{U}_{nk}\left[G_{ov}^{aug}(O_i,O_j;\hat \alpha^{(n,k)})-G_{ov}^{aug}(O_i,O_j;\alpha^o)\right]\\
			&+\dfrac{1}{K}\sum_{k=1}^K\mathbb{U}_{nk}\left[G_{ov}^{aug}(O_i,O_j;\alpha^o)\right]-\psi_{ov}^{o}\\
			=&\dfrac{1}{K}\sum_{k=1}^K\{\mathbb{U}_{nk}-\mathbb{E}_k\}\left[G_{ov}^{aug}(O_i,O_j;\hat \alpha^{(n,k)})-G_{ov}^{aug}(O_i,O_j;\alpha^o)\right]\\
			&+\dfrac{1}{K}\sum_{k=1}^K\mathbb{E}_{k}\left[G_{ov}^{aug}(O_i,O_j;\hat \alpha^{(n,k)})-G_{ov}^{aug}(O_i,O_j;\alpha^o)\right]\\
			&+\dfrac{1}{K}\sum_{k=1}^K\mathbb{U}_{nk}\left[G_{ov}^{aug}(O_i,O_j;\alpha^o)\right]-\psi_{ov}^{o}\\
			=:&\dfrac{1}{K}\sum_{k=1}^K(Q_{31,k}+Q_{32,k}+Q_{33,k}).
		\end{align*}
		From the classical theory of \(U\)-statistics in \citet{hoeffding1948class}, we know that
		\begin{align*}
			Q_{33,k}=&\dfrac{1}{n_K}\sum_{i\in I_k}
			\left\{\mathbb{E}[G_{ov}^{aug}(O_i,O_j;\alpha^o)+G_{ov}^{aug}(O_j,O_i;\alpha^o)\mid O_i]-2\psi_{ov}^o\right\}
			+o_p(n^{-0.5})\\=&\dfrac{1}{n_K}\sum_{i\in I_k}\varphi_{ov}(O_i)+o_p(n^{-0.5}).\\
			\dfrac{1}{K}\sum_{k=1}^KQ_{33,k}=&\dfrac{1}{Kn_K}\sum_{k=1}^K\sum_{i\in I_k}\varphi_{ov}(O_i)+o_p(n^{-0.5})
			=\dfrac{1}{n}\sum_{i=1}^n\varphi_{ov}(O_i)+o_p(n^{-0.5}).
		\end{align*}
		Thus, by the central limit theorem, $\sqrt n\,K^{-1}\sum_{k=1}^KQ_{33,k}$ converges in distribution to a normal distribution with mean zero and variance $\mathbb{E}[\varphi_{ov}(O)^2]$. The remaining task is to prove that $Q_{31,k},\,Q_{32,k}=o_p(n^{-0.5})$. First, by Lemma~\ref{lem: mixed bias property for overall} and the Cauchy--Schwarz inequality, it is easy to see that
		\begin{align*}
			\lvert Q_{32,k}\rvert=&\left|\mathbb{E}_{k}\left[G_{ov}^{aug}(O_i,O_j;\hat \alpha^{(n,k)})-G_{ov}^{aug}(O_i,O_j;\alpha^o)\right]\right|\\
			\lesssim& \|\hat f^{(n,k)}-f^o\|_2\cdot\{ \|\hat f^{(n,k)}-f^o\|_2+\|\hat \omega^{(n,k)}-\omega^o\|_2\\
		&\qquad+\|\hat \gamma^{(n,k)}-\gamma^o\|_2+\|\hat \xi^{(n,k)}-\xi^o\|_2\}\\
			&+\|\hat \kappa^{(n,k)}-\kappa^o\|_2\cdot\{\|\hat \kappa^{(n,k)}-\kappa^o\|_2+\|\hat f^{(n,k)}-f^o\|_2+\|\hat \gamma^{(n,k)}-\gamma^o\|_2\}=o_p(n^{-0.5}).
		\end{align*}
		By symmetrizing the kernel, applying the full Hoeffding variance decomposition (including the second-order degenerate component), and using conditional Chebyshev's inequality, we obtain
		\begin{align}
			&\mathbb{E}_k[I\{|Q_{31,k}|\geq \epsilon_0\}]\notag\\
			\leq&\dfrac{1}{\epsilon_0^2}
			\mathbb{E}_k\left[\left\{\{\mathbb{U}_{nk}-\mathbb{E}_k\}\left[G_{ov}^{aug}(O_i,O_j;\hat \alpha^{(n,k)})-G_{ov}^{aug}(O_i,O_j;\alpha^o)\right]\right\}^2\right] \notag\\
			=&\dfrac{1}{\epsilon_0^2}\text{Var}_k[\mathbb{U}_{nk}[G_{ov}^{aug}(O_i,O_j;\hat \alpha^{(n,k)})-G_{ov}^{aug}(O_i,O_j;\alpha^o)]]\notag\\
			\lesssim&\dfrac{4}{\epsilon_0^2n_K}\mathbb{E}_k[|G_{ov}^{aug}(O_i,O_j;\hat \alpha^{(n,k)})-G_{ov}^{aug}(O_i,O_j;\alpha^o)|^2]\notag\\
			\lesssim&\dfrac{4}{\epsilon_0^2n_K}\left\{\|\hat f^{(n,k)}-f^o\|_2^2
			+\|\hat \kappa^{(n,k)}-\kappa^o\|_2^2+\|\hat \omega^{(n,k)}-\omega^o\|_2^2\right\}\notag\\
			&+\dfrac{4}{\epsilon_0^2n_K}\left\{
			\|\hat \gamma^{(n,k)}-\gamma^o\|_2^2+\|\hat \xi^{(n,k)}-\xi^o\|_2^2
			\right\}\label{exp: 2}.
		\end{align}
		Taking expectation over the training observations and applying the preceding bound with threshold $\epsilon_0/\sqrt{n_K}$ gives
		\begin{align*}
			&\Pr(|\sqrt{n_K}Q_{31,k}|\geq\epsilon_0)\\
			\lesssim&
			\dfrac{1}{\epsilon_0^2}\left\{\mathbb{E}\left[\|\hat f^{(n,k)}-f^o\|_2^2\right]
			+\mathbb{E}\left[\|\hat \kappa^{(n,k)}-\kappa^o\|_2^2\right]
			+\mathbb{E}\left[\|\hat \omega^{(n,k)}-\omega^o\|_2^2\right]\right\}\\
			&+\dfrac{1}{\epsilon_0^2}\left\{
			\mathbb{E}\left[\|\hat \gamma^{(n,k)}-\gamma^o\|_2^2\right]
			+\mathbb{E}\left[\|\hat \xi^{(n,k)}-\xi^o\|_2^2\right]
			\right\}=o(1).
		\end{align*}
		Since $K$ is fixed and $n=Kn_K$, this implies $Q_{31,k}=o_p(n^{-0.5})$. This finishes the proof of the asymptotic normality result.
		%		\begin{align*}
			%			(\hat\sigma_{ov}^{(n,k)})^2:=\dfrac{1}{n_K}\sum_{i\in I_k} \left\{
			%			\dfrac{1}{n_K-1}\sum_{j\in I_k,j\neq i}\{G_{ov}^{aug}(O_i,O_j;\hat\alpha^{(n,k)})+G_{ov}^{aug}(O_j,O_i;\hat\alpha^{(n,k)})\}-2\hat\psi_{ov}^{(n)}\right\}^2.
			%		\end{align*}
		
		To prove the consistency of the variance estimator $(\hat\sigma_{ov}^{(n,k)})^2$, we first define
		\begin{align*}
			(\tilde\sigma_{ov}^{(n,k)})^2:=\dfrac{1}{n_K}\sum_{i\in I_k} \left\{
			\dfrac{1}{n_K-1}\sum_{j\in I_k,j\neq i}\{G_{ov}^{aug}(O_i,O_j;\alpha^o)+G_{ov}^{aug}(O_j,O_i;\alpha^o)\}-2\psi_{ov}^o\right\}^2.
		\end{align*}
		Conditional on $O_i$, the summands indexed by $j\neq i$ are independent. Thus, by the uniform boundedness of $G_{ov}^{aug}(\cdot,\cdot;\alpha^o)$,
        \begin{align*}
            &\mathbb{E}\left[\dfrac{1}{n_K}\sum_{i\in I_k}\left\{\begin{aligned}
                &\dfrac{1}{n_K-1}\sum_{j\in I_k,j\neq i}\{G_{ov}^{aug}(O_i,O_j;\alpha^o)+G_{ov}^{aug}(O_j,O_i;\alpha^o)\}\\
                &\qquad-2\psi_{ov}^o-\varphi_{ov}(O_i)
            \end{aligned}\right\}^2\right]\\
            &\qquad\lesssim\dfrac{1}{n_K-1}=O(n_K^{-1}).
        \end{align*}
        By Markov's and Cauchy--Schwarz inequalities, this implies that
		\begin{align*}
			(\tilde\sigma_{ov}^{(n,k)})^2=\dfrac{1}{n_K}\sum_{i\in I_k}\varphi_{ov}(O_i)^2+o_p(1),
		\end{align*}
		which converges in probability to $(\sigma_{ov}^o)^2=\mathbb{E}[\varphi_{ov}(O)^2]$. 
		Next, we control the difference between $(\hat\sigma_{ov}^{(n,k)})^2$ and $(\tilde\sigma_{ov}^{(n,k)})^2$ as follows.
		Since all the nuisance functions are bounded in probability, 
		\begin{align*}
			&\left|(\hat\sigma_{ov}^{(n,k)})^2-(\tilde\sigma_{ov}^{(n,k)})^2\right|\\
			\lesssim&\dfrac{1}{n_K}\sum_{i\in I_k}\left|\begin{array}{l}
				\dfrac{1}{n_K-1}\sum_{j\in I_k,j\neq i}\{G_{ov}^{aug}(O_i,O_j;\hat\alpha^{(n,k)})+G_{ov}^{aug}(O_j,O_i;\hat\alpha^{(n,k)})\}-2\hat\psi_{ov}^{(n)}\\
				-\dfrac{1}{n_K-1}\sum_{j\in I_k,j\neq i}\{G_{ov}^{aug}(O_i,O_j;\alpha^o)+G_{ov}^{aug}(O_j,O_i;\alpha^o)\}+2\psi_{ov}^o\\
			\end{array}\right|\\
			\lesssim& \left|\hat\psi_{ov}^{(n)}-\psi_{ov}^o\right|
			+\dfrac{1}{n_K(n_K-1)}\sum_{i,j\in I_k,j\neq i}\left|G_{ov}^{aug}(O_i,O_j;\hat\alpha^{(n,k)})-G_{ov}^{aug}(O_i,O_j;\alpha^o)\right|.
		\end{align*}
		The first quantity $\left|\hat\psi_{ov}^{(n)}-\psi_{ov}^o\right|$ converges in probability to zero by asymptotic normality. The second quantity can be controlled by the Chebyshev inequality as follows.
		\begin{align*}
			&\mathbb{E}_k[I\{\mathbb{U}_{nk}[|G_{ov}^{aug}(O_i,O_j;\hat\alpha^{(n,k)})-G_{ov}^{aug}(O_i,O_j;\alpha^o)|]\geq \epsilon_0\}]\\
			\lesssim&\dfrac{1}{\epsilon_0^2}\left\{\|\hat f^{(n,k)}-f^o\|_2^2
			+\|\hat \kappa^{(n,k)}-\kappa^o\|_2^2+\|\hat \omega^{(n,k)}-\omega^o\|_2^2\right\}\\
			&+\dfrac{1}{\epsilon_0^2}\left\{
			\|\hat \gamma^{(n,k)}-\gamma^o\|_2^2+\|\hat \xi^{(n,k)}-\xi^o\|_2^2
			\right\}.
		\end{align*}
		This bound follows from an argument analogous to that for Equation~\eqref{exp: 2}. This implies that $\left|(\hat\sigma_{ov}^{(n,k)})^2-(\tilde\sigma_{ov}^{(n,k)})^2\right|=o_p(1)$, finishing the proof of  Theorem~\ref{thm: asymptotic normality for overall}.
		% \end{proof}
	
	\subsection{Proof of Theorem~\ref{thm: asymptotic normality for complier}}
	% \begin{proof}[Proof of Theorem~\ref{thm: asymptotic normality for complier}:]
		Recall that $\hat \psi_{den}^{(n)}=\frac{1}{K}\sum_{k=1}^K\mathbb{E}_{nk}\left[
		G_{den}^{aug}(O;\hat \beta^{(n,k)})
		\right]$.
		\begin{align*}
			&\hat{\psi}_{co}^{(n)}-\psi_{co}^o\\
			=&\dfrac{\frac{1}{K}\sum_{k=1}^K\mathbb{U}_{nk}\left[
				G_{num}^{aug}(O_1,O_2;\hat \beta^{(n,k)})
				\right]}{\left(\hat \psi_{den}^{(n)}\right)^2}
			-\dfrac{\mathbb{E}[G_{num}^{aug}(O_1,O_2;\beta^o)]}{(\psi_{den}^o)^2}\\
			=&\dfrac{\frac{1}{K}\sum_{k=1}^K\mathbb{U}_{nk}\left[
				G_{num}^{aug}(O_1,O_2;\hat \beta^{(n,k)})
				\right]-\mathbb{E}[G_{num}^{aug}(O_1,O_2;\beta^o)]}
			{\left(\hat \psi_{den}^{(n)}\right)^2}\\
			&+\left\{\dfrac{1}{(\hat\psi_{den}^{(n)})^2}-\dfrac{1}{(\psi_{den}^o)^2}\right\}\mathbb{E}[G_{num}^{aug}(O_1,O_2;\beta^o)]\\
			=&\dfrac{\frac{1}{K}\sum_{k=1}^K\mathbb{U}_{nk}\left[
				G_{num}^{aug}(O_1,O_2;\hat \beta^{(n,k)})
				\right]-\mathbb{E}[G_{num}^{aug}(O_1,O_2;\beta^o)]}
			{\left(\psi_{den}^o\right)^2}(1+o_p(1))\\
			&-2\left\{\dfrac{\hat\psi_{den}^{(n)}-\psi_{den}^o}{(\psi_{den}^o)^3}\right\}\mathbb{E}[G_{num}^{aug}(O_1,O_2;\beta^o)](1+o_p(1))\\
			=:&\dfrac{\sum_{k=1}^KQ_{41,k}/K}{\left(\psi_{den}^o\right)^2}(1+o_p(1))
			-2\dfrac{\sum_{k=1}^KQ_{42,k}/K}{(\psi_{den}^o)^3}\mathbb{E}[G_{num}^{aug}(O_1,O_2;\beta^o)](1+o_p(1)).
		\end{align*}
		We can see that
		\begin{align*}
			Q_{41,k}=&\mathbb{U}_{nk}\left[
			G_{num}^{aug}(O_1,O_2;\hat \beta^{(n,k)})
			\right]-\mathbb{E}[G_{num}^{aug}(O_1,O_2;\beta^o)]\\
			=&\{\mathbb{U}_{nk}-\mathbb{E}_k\}\left[
			G_{num}^{aug}(O_1,O_2;\hat \beta^{(n,k)})
			-
			G_{num}^{aug}(O_1,O_2;\beta^o)
			\right]\\
			&+\mathbb{E}_k\left[
			G_{num}^{aug}(O_1,O_2;\hat \beta^{(n,k)})
			-
			G_{num}^{aug}(O_1,O_2;\beta^o)
			\right]\\
			&+\mathbb{U}_{nk}\left[
			G_{num}^{aug}(O_1,O_2;\beta^o)
			\right]-
			\mathbb{E}[G_{num}^{aug}(O_1,O_2;\beta^o)]\\
			=:&Q_{411,k}+Q_{412,k}+Q_{413,k}.
		\end{align*}
		We can verify that $Q_{411,k}=o_p(n^{-0.5})$ by the same discussion as in Equation~\eqref{exp: 2}. $Q_{412,k}=o_p(n^{-0.5})$ by Lemma~\ref{lem: mixed bias property for complier} and the Cauchy--Schwarz inequality. Furthermore,
		\begin{align*}
			Q_{413,k}=&\dfrac{1}{n_K}\sum_{i\in I_k}
			\mathbb{E}[G_{num}^{aug}(O_i,O_j;\beta^o)+G_{num}^{aug}(O_j,O_i;\beta^o)\mid O_i]\\
			&-2\mathbb{E}[G_{num}^{aug}(O_1,O_2;\beta^o)]+o_p(n^{-0.5}).
		\end{align*}
		Analogously, we can deduce that
		\begin{align*}
			Q_{42,k}=\dfrac{1}{n_K}\sum_{i\in I_k}
			G_{den}^{aug}(O_i;\beta^o)-\psi_{den}^o+o_p(n^{-0.5}).
		\end{align*}
		Now we can merge things together to get
		\begin{align*}
			&\hat{\psi}_{co}^{(n)}-\psi_{co}^o\\
			=&\dfrac{1}{\left(\psi_{den}^o\right)^2}\dfrac{1}{K}\sum_{k=1}^KQ_{41,k}
			-2\dfrac{\mathbb{E}[G_{num}^{aug}(O_1,O_2;\beta^o)]}{(\psi_{den}^o)^3}\dfrac{1}{K}\sum_{k=1}^KQ_{42,k}+o_p(n^{-0.5})\\
			=&\dfrac{1}{\left(\psi_{den}^o\right)^2}\dfrac{1}{n}\sum_{i=1}^n
			\left\{\mathbb{E}[G_{num}^{aug}(O_i,O_j;\beta^o)+G_{num}^{aug}(O_j,O_i;\beta^o)\mid O_i]
			-2\mathbb{E}[G_{num}^{aug}(O_1,O_2;\beta^o)]\right\}\\
			&-2\dfrac{\mathbb{E}[G_{num}^{aug}(O_1,O_2;\beta^o)]}{(\psi_{den}^o)^3}\dfrac{1}{n}\sum_{i=1}^n
			\{G_{den}^{aug}(O_i;\beta^o)-\psi_{den}^o\}+o_p(n^{-0.5})\\
			=&\dfrac{1}{\left(\psi_{den}^o\right)^2}\dfrac{1}{n}\sum_{i=1}^n
			\mathbb{E}[G_{num}^{aug}(O_i,O_j;\beta^o)+G_{num}^{aug}(O_j,O_i;\beta^o)\mid O_i]\\
			&-2\dfrac{\mathbb{E}[G_{num}^{aug}(O_1,O_2;\beta^o)]}{(\psi_{den}^o)^3}\dfrac{1}{n}\sum_{i=1}^n
			G_{den}^{aug}(O_i;\beta^o)+o_p(n^{-0.5})\\
			=&\dfrac{1}{n}\sum_{i=1}^n\left\{\begin{aligned}&\dfrac{1}{\left(\psi_{den}^o\right)^2}
			\mathbb{E}[G_{num}^{aug}(O_i,O_j;\beta^o)+G_{num}^{aug}(O_j,O_i;\beta^o)\mid O_i]\\&-\dfrac{2\psi_{co}^o}{\psi_{den}^o}G_{den}^{aug}(O_i;\beta^o)\end{aligned}\right\}+o_p(n^{-0.5})\\
			=&\dfrac{1}{n}\sum_{i=1}^n\varphi_{co}(O_i)+o_p(n^{-0.5}),
		\end{align*}
		where $\varphi_{co}(O_i)$ is defined in Equation~\eqref{eq: EIF complier}. By the central limit theorem, we can deduce that $\sqrt{n}\{\hat\psi_{co}^{(n)}-\psi_{co}^o\}$ converges in distribution to a normal distribution with mean zero and variance $\mathbb{E}[\varphi_{co}(O)^2]$. The proof of consistency of the variance estimator $(\hat\sigma_{co}^{(n)})^2$ is omitted because it is analogous to that for Theorem~\ref{thm: asymptotic normality for overall}.
		% \end{proof}
	
	\section{Proof of Lemmas}
	The proof of Lemma~\ref{lem: overall} can be found in \citet{wang2018bounded}, which is omitted.
	\subsection{Proof of Lemma~\ref{lem: complier}}
	% \begin{proof}[Proof of Lemma~\ref{lem: complier}]
		Let $\varphi$ be any measurable function for which the expectations below exist, and let $q:\{0,1\}\to\mathbb{R}$. By consistency, the exclusion restriction, and IV independence, we can decompose the conditional expectations according to the four compliance types:
		\begin{align*}
			\mathbb{E}[q(A)\varphi(Y)\mid Z=1,L]=&\mathbb{E}[q(A)\varphi(Y)I\{A(1)=1,A(0)=0\}\mid Z=1,L]\\
			&+\mathbb{E}[q(A)\varphi(Y)I\{A(1)=1,A(0)=1\}\mid Z=1,L]\\
			&+\mathbb{E}[q(A)\varphi(Y)I\{A(1)=0,A(0)=0\}\mid Z=1,L]\\
			&+\mathbb{E}[q(A)\varphi(Y)I\{A(1)=0,A(0)=1\}\mid Z=1,L]\\
			=&\mathbb{E}[q(1)\varphi(Y(1))I\{A(1)=1,A(0)=0\}\mid L]\\
			&+\mathbb{E}[q(1)\varphi(Y(1))I\{A(1)=1,A(0)=1\}\mid L]\\
			&+\mathbb{E}[q(0)\varphi(Y(0))I\{A(1)=0,A(0)=0\}\mid L]\\
			&+\mathbb{E}[q(0)\varphi(Y(0))I\{A(1)=0,A(0)=1\}\mid L];\\
			\mathbb{E}[q(A)\varphi(Y)\mid Z=0,L]=&\mathbb{E}[q(0)\varphi(Y(0))I\{A(1)=1,A(0)=0\}\mid L]\\
			&+\mathbb{E}[q(1)\varphi(Y(1))I\{A(1)=1,A(0)=1\}\mid L]\\
			&+\mathbb{E}[q(0)\varphi(Y(0))I\{A(1)=0,A(0)=0\}\mid L]\\
			&+\mathbb{E}[q(1)\varphi(Y(1))I\{A(1)=0,A(0)=1\}\mid L].
		\end{align*}
		Taking the difference gives
		\begin{align*}
			&\mathbb{E}[q(A)\varphi(Y)\mid Z=1,L]-\mathbb{E}[q(A)\varphi(Y)\mid Z=0,L]\\
			=&\mathbb{E}[\{q(1)\varphi(Y(1))-q(0)\varphi(Y(0))\}(I\{A(1)>A(0)\}-I\{A(1)<A(0)\})\mid L].
		\end{align*}
		Taking $q(a)=a$ and $q(a)=a-1$, respectively, and integrating over $L$ yields
		\begin{align*}
			&\mathbb{E}[\varphi(Y(1))\{I\{A(1)>A(0)\}-I\{A(1)<A(0)\}\}]\\
			=&\mathbb{E}[\mathbb{E}[A\varphi(Y)\mid Z=1,L]-\mathbb{E}[A\varphi(Y)\mid Z=0,L]]
			\\=&\mathbb{E}\left[\dfrac{2Z-1}{f^o(Z\mid L)}A\varphi(Y)\right],\\
			&\mathbb{E}[\varphi(Y(0))\{I\{A(1)>A(0)\}-I\{A(1)<A(0)\}\}]\\
			=&\mathbb{E}[\mathbb{E}[(A-1)\varphi(Y)\mid Z=1,L]-\mathbb{E}[(A-1)\varphi(Y)\mid Z=0,L]]\\
			=&\mathbb{E}\left[\dfrac{2Z-1}{f^o(Z\mid L)}(A-1)\varphi(Y)\right].
		\end{align*}
		This finishes the proof of Lemma~\ref{lem: complier}.
		% \end{proof}

	\subsection{Proof of Lemma~\ref{lem: nudge}}
	% \begin{proof}[Proof of Lemma~\ref{lem: nudge}:]
    We directly calculate that
		\begin{align}
			&\mathbb{E}[\varphi(Y(a))(I\{A(1)>A(0)\} - I\{A(1)<A(0)\})\mid L,U]\notag\\
			=&\mathbb{E}[\varphi(Y(a))\{I\{C=co\} - I\{C=de\}\}\mid L,U]\label{exp: 12}\\
			=&\mathbb{E}[\varphi(Y(a))\mid L,U]
			\cdot\mathbb{E}[(I\{C=co\} - I\{C=de\})\mid L,U]\label{exp: 11}\\
			=&\mathbb{E}[\varphi(Y(a))\mid L,U]
			\cdot\mathbb{E}[(I\{C=co\} - I\{C=de\})I(N=1)\mid L,U]\notag\\
			=&\mathbb{E}[\varphi(Y(a))\mid L,U]
			\cdot\mathbb{E}[I\{C=co\} - I\{C=de\}\mid N=1, L,U]
			\cdot \Pr(N=1\mid L,U)\notag\\
			=&\mathbb{E}[\varphi(Y(a))\mid L,U]
			\cdot\mathbb{E}[I\{C=co\} - I\{C=de\}\mid N=1]
			\cdot \Pr(N=1\mid L,U)\label{exp: 13}\\
			=&\mathbb{E}[\varphi(Y(a))I\{N=1\}\mid L,U]
			\cdot\mathbb{E}[I\{C=co\} - I\{C=de\}\mid N=1].\label{exp: 14}
		\end{align}
		Equation~\eqref{exp: 12} follows from the definition of the compliance type $C$.
		Equation~\eqref{exp: 11} follows by Assumption~\ref{as: independent compliance type nudge} that $C\perp Y(a)\mid L,U$.
		Equation~\eqref{exp: 13} follows by Assumption~\ref{as: independent compliance type nudge} that $C\perp \{U,L\}\mid N=1$. 
		Equation~\eqref{exp: 14} follows by Assumption~\ref{as: independent compliance type nudge} that $C\perp Y(a)\mid L,U$.
		Now we integrate $L,\,U$ and get
		\begin{align*}
			&\mathbb{E}[\varphi(Y(a))(I\{A(1)>A(0)\} - I\{A(1)<A(0)\})]\\
			=&\mathbb{E}[\varphi(Y(a))I\{N=1\}]
			\cdot\mathbb{E}[I\{C=co\} - I\{C=de\}\mid N=1].
		\end{align*}
		This finishes the proof of Lemma~\ref{lem: nudge}.
		% \end{proof}

	\subsection{Proof of Lemma~\ref{lem: mixed bias property for overall}}
	% \begin{proof}[Proof of Lemma~\ref{lem: mixed bias property for overall}]
		To deduce the mixed bias property, note that
		\begin{align*}
			&\mathbb{E}[G_{ov}^{aug}(O_1,O_2;f,\kappa,\omega,\gamma,\xi)]-\psi_{ov}^o
			\\=&\mathbb{E}[G_{ov}^{aug}(O_1,O_2;f,\kappa,\omega,\gamma,\xi)]-\mathbb{E}[G_{ov}^{aug}(O_1,O_2;f^o,\kappa,\omega,\gamma,\xi)]
			\\&+\mathbb{E}[G_{ov}^{aug}(O_1,O_2;f^o,\kappa,\omega,\gamma,\xi)]-\psi_{ov}^o.
		\end{align*}
		We can control these two terms separately.
		\begin{align*}
			&\mathbb{E}[G_{ov}^{aug}(O_1,O_2;f^o,\kappa,\omega,\gamma,\xi)]-\psi_{ov}^o\\
			=&\mathbb{E}\left[\dfrac{2Z_1-1}{f^o(Z_1\mid  L_1)}\dfrac{A_1}{\kappa(L_1)}\dfrac{2Z_2-1}{f^o(Z_2\mid  L_2)}\dfrac{A_2-1}{\kappa(L_2)}h\{Y_1,Y_2\}\right]-\psi_{ov}^o\\
			&+\mathbb{E}\left[\left(1-\dfrac{2Z_1-1}{f^o(Z_1\mid  L_1)}\dfrac{A_1-\omega(L_1)}{\kappa(L_1)}\right)\gamma(1,L_1)
			-\dfrac{2Z_1-1}{f^o(Z_1\mid L_1)}\dfrac{\xi(1,L_1)}{\kappa(L_1)}\right]\\
			&+\mathbb{E}\left[\left(1-\dfrac{2Z_2-1}{f^o(Z_2\mid  L_2)}\dfrac{A_2-\omega(L_2)}{\kappa(L_2)}\right)\gamma(2,L_2)
			-\dfrac{2Z_2-1}{f^o(Z_2\mid L_2)}\dfrac{\xi(2,L_2)}{\kappa(L_2)}\right]\\
			=&\mathbb{E}\left[\dfrac{2Z_1-1}{f^o(Z_1\mid  L_1)}\dfrac{A_1}{\kappa(L_1)}\dfrac{2Z_2-1}{f^o(Z_2\mid  L_2)}\dfrac{A_2-1}{\kappa(L_2)}h\{Y_1,Y_2\}\right]-\psi_{ov}^o\\
			&+\mathbb{E}\left[\left(1-\mathbb{E}\left[\dfrac{2Z_1-1}{f^o(Z_1\mid  L_1)}\dfrac{A_1-\omega(L_1)}{\kappa(L_1)}\middle|  L_1\right]\right)\gamma(1,L_1)
			-\mathbb{E}\left[\dfrac{2Z_1-1}{f^o(Z_1\mid L_1)}\middle|  L_1\right]\dfrac{\xi(1,L_1)}{\kappa(L_1)}\right]\\
			&+\mathbb{E}\left[\left(1-\mathbb{E}\left[\dfrac{2Z_2-1}{f^o(Z_2\mid  L_2)}\dfrac{A_2-\omega(L_2)}{\kappa(L_2)}\middle|  L_2\right]\right)\gamma(2,L_2)
			-\mathbb{E}\left[\dfrac{2Z_2-1}{f^o(Z_2\mid L_2)}\middle|  L_2\right]\dfrac{\xi(2,L_2)}{\kappa(L_2)}\right]\\
			=&\mathbb{E}\left[\dfrac{2Z_1-1}{f^o(Z_1\mid  L_1)}\dfrac{A_1}{\kappa(L_1)}\dfrac{2Z_2-1}{f^o(Z_2\mid  L_2)}\dfrac{A_2-1}{\kappa(L_2)}h\{Y_1,Y_2\}\right]-\psi_{ov}^o\\
			&+\mathbb{E}\left[\left(1-\dfrac{\kappa^o(L_1)}{\kappa(L_1)}\right)\gamma(1,L_1)\right]
			+\mathbb{E}\left[\left(1-\dfrac{\kappa^o(L_2)}{\kappa(L_2)}\right)\gamma(2,L_2)\right]\\
			=&\mathbb{E}\left[\dfrac{2Z_1-1}{f^o(Z_1\mid  L_1)}\dfrac{A_1}{\kappa(L_1)}\dfrac{2Z_2-1}{f^o(Z_2\mid  L_2)}\dfrac{A_2-1}{\kappa(L_2)}h\{Y_1,Y_2\}\right]-\psi_{ov}^o\\
			&+\mathbb{E}\left[\left(1-\dfrac{\kappa^o(L_1)}{\kappa(L_1)}\right)(\gamma(1,L_1)-\gamma^o(1,L_1))\right]
			+\mathbb{E}\left[\left(1-\dfrac{\kappa^o(L_2)}{\kappa(L_2)}\right)(\gamma(2,L_2)-\gamma^o(2,L_2))\right]\\
			&+\mathbb{E}\left[\left(1-\dfrac{\kappa^o(L_1)}{\kappa(L_1)}\right)\gamma^o(1,L_1)\right]
			+\mathbb{E}\left[\left(1-\dfrac{\kappa^o(L_2)}{\kappa(L_2)}\right)\gamma^o(2,L_2)\right]\\
			=&\mathbb{E}\left[\dfrac{2Z_1-1}{f^o(Z_1\mid  L_1)}\dfrac{A_1}{\kappa(L_1)}\dfrac{2Z_2-1}{f^o(Z_2\mid  L_2)}\dfrac{A_2-1}{\kappa(L_2)}h\{Y_1,Y_2\}\right]+\psi_{ov}^o\\
			&+\mathbb{E}\left[\left(1-\dfrac{\kappa^o(L_1)}{\kappa(L_1)}\right)(\gamma(1,L_1)-\gamma^o(1,L_1))\right]
			+\mathbb{E}\left[\left(1-\dfrac{\kappa^o(L_2)}{\kappa(L_2)}\right)(\gamma(2,L_2)-\gamma^o(2,L_2))\right]\\
			&-\mathbb{E}\left[\dfrac{\kappa^o(L_1)}{\kappa(L_1)}\gamma^o(1,L_1)\right]
			-\mathbb{E}\left[\dfrac{\kappa^o(L_2)}{\kappa(L_2)}\gamma^o(2,L_2)\right]\\
			=&\mathbb{E}\left[\dfrac{2Z_1-1}{f^o(Z_1\mid  L_1)}\left\{\dfrac{A_1}{\kappa(L_1)}-\dfrac{A_1}{\kappa^o(L_1)}\right\}\dfrac{2Z_2-1}{f^o(Z_2\mid  L_2)}\left\{\dfrac{A_2-1}{\kappa(L_2)}-\dfrac{A_2-1}{\kappa^o(L_2)}\right\}h\{Y_1,Y_2\}\right]\\ 
			&+\mathbb{E}\left[\left(1-\dfrac{\kappa^o(L_1)}{\kappa(L_1)}\right)(\gamma(1,L_1)-\gamma^o(1,L_1))\right]
			+\mathbb{E}\left[\left(1-\dfrac{\kappa^o(L_2)}{\kappa(L_2)}\right)(\gamma(2,L_2)-\gamma^o(2,L_2))\right].
		\end{align*}
		The last step follows since
		\begin{align*}
			&\mathbb{E}\left[\dfrac{2Z_1-1}{f^o(Z_1\mid  L_1)}\dfrac{A_1}{\kappa(L_1)}\dfrac{2Z_2-1}{f^o(Z_2\mid  L_2)}\dfrac{A_2-1}{\kappa^o(L_2)}h\{Y_1,Y_2\}\right]\\
			=&\mathbb{E}\left[\dfrac{2Z_1-1}{f^o(Z_1\mid  L_1)}\dfrac{A_1}{\kappa(L_1)}\mathbb{E}\left[\dfrac{2Z_2-1}{f^o(Z_2\mid  L_2)}\dfrac{A_2-1}{\kappa^o(L_2)}h\{Y_1,Y_2\}\middle|  Y_1\right]\right]\\
			=&\mathbb{E}\left[\dfrac{2Z_1-1}{f^o(Z_1\mid  L_1)}\dfrac{A_1}{\kappa(L_1)}\eta^o(1,Y_1)\right]\\
			=&\mathbb{E}\left[\dfrac{\kappa^o(L_1)}{\kappa(L_1)}\mathbb{E}\left[\dfrac{2Z_1-1}{f^o(Z_1\mid  L_1)}\dfrac{A_1}{\kappa^o(L_1)}\eta^o(1,Y_1)\middle| L_1\right]\right]
			=\mathbb{E}\left[\dfrac{\kappa^o(L_1)}{\kappa(L_1)}\gamma^o(1,L_1)\right].
		\end{align*}
		Similarly,
		\begin{align*}
			\mathbb{E}\left[\dfrac{2Z_1-1}{f^o(Z_1\mid  L_1)}\dfrac{A_1}{\kappa^o(L_1)}\dfrac{2Z_2-1}{f^o(Z_2\mid  L_2)}\dfrac{A_2-1}{\kappa(L_2)}h\{Y_1,Y_2\}\right]
			=\mathbb{E}\left[\dfrac{\kappa^o(L_2)}{\kappa(L_2)}\gamma^o(2,L_2)\right].
		\end{align*}
		Now we have that
		\begin{equation}\label{exp: 1}
			\begin{aligned}
				&\mathbb{E}[G_{ov}^{aug}(O_1,O_2;f^o,\kappa,\omega,\gamma,\xi)]-\psi_{ov}^o\\
				=&\mathbb{E}\left[\dfrac{2Z_1-1}{f^o(Z_1\mid  L_1)}\left\{\dfrac{A_1}{\kappa(L_1)}-\dfrac{A_1}{\kappa^o(L_1)}\right\}\dfrac{2Z_2-1}{f^o(Z_2\mid  L_2)}\left\{\dfrac{A_2-1}{\kappa(L_2)}-\dfrac{A_2-1}{\kappa^o(L_2)}\right\}h\{Y_1,Y_2\}\right]\\ 
				&+\mathbb{E}\left[\left(1-\dfrac{\kappa^o(L_1)}{\kappa(L_1)}\right)(\gamma(1,L_1)-\gamma^o(1,L_1))\right]
				+\mathbb{E}\left[\left(1-\dfrac{\kappa^o(L_2)}{\kappa(L_2)}\right)(\gamma(2,L_2)-\gamma^o(2,L_2))\right].
			\end{aligned}
		\end{equation}
		On the other hand,
		\begin{align*}
			&\mathbb{E}\left[G_{ov}^{aug}(O_1,O_2;f,\kappa,\omega,\gamma,\xi)-G_{ov}^{aug}(O_1,O_2;f^o,\kappa,\omega,\gamma,\xi)\right]\\
			=&\mathbb{E}\left[\dfrac{2Z_1-1}{f(Z_1\mid  L_1)}\dfrac{A_1}{\kappa(L_1)}\dfrac{2Z_2-1}{f(Z_2\mid  L_2)}\dfrac{A_2-1}{\kappa(L_2)}h\{Y_1,Y_2\}\right]\\
			&-\mathbb{E}\left[\dfrac{2Z_1-1}{f^o(Z_1\mid  L_1)}\dfrac{A_1}{\kappa(L_1)}\dfrac{2Z_2-1}{f^o(Z_2\mid  L_2)}\dfrac{A_2-1}{\kappa(L_2)}h\{Y_1,Y_2\}\right]\\
			&+\mathbb{E}\left[\left(\dfrac{2Z_1-1}{f^o(Z_1\mid  L_1)}-\dfrac{2Z_1-1}{f(Z_1\mid  L_1)}\right)\dfrac{A_1-\omega(L_1)}{\kappa(L_1)}\gamma(1,L_1)\right]\\
			&+\mathbb{E}\left[\left(\dfrac{2Z_2-1}{f^o(Z_2\mid  L_2)}-\dfrac{2Z_2-1}{f(Z_2\mid  L_2)}\right)\dfrac{A_2-\omega(L_2)}{\kappa(L_2)}\gamma(2,L_2)\right]\\
			&+\mathbb{E}\left[\left(\dfrac{2Z_1-1}{f^o(Z_1\mid  L_1)}-\dfrac{2Z_1-1}{f(Z_1\mid  L_1)}\right)\dfrac{\xi(1,L_1)}{\kappa(L_1)}\right]\\
			&+\mathbb{E}\left[\left(\dfrac{2Z_2-1}{f^o(Z_2\mid  L_2)}-\dfrac{2Z_2-1}{f(Z_2\mid  L_2)}\right)\dfrac{\xi(2,L_2)}{\kappa(L_2)}\right]\\
			=:&Q_{51}-Q_{52}+Q_{53}+Q_{54}+Q_{55}+Q_{56}.
		\end{align*}
		Before calculating $Q_{51},\ldots,Q_{56}$ separately, note that
		\begin{align*}
			&\mathbb{E}\left[\dfrac{Z}{f(L)}A\middle|  L\right]=\dfrac{f^o(L)}{f(L)}\{\kappa^o(L)+\omega^o(L)\},\\
			&\mathbb{E}\left[\dfrac{1-Z}{1-f(L)}A\middle|  L\right]=\dfrac{1-f^o(L)}{1-f(L)}\omega^o(L),\\
			&\mathbb{E}\left[\dfrac{2Z-1}{f(Z\mid L)}A\middle|  L\right]=\dfrac{f^o(L)}{f(L)}\kappa^o(L)+\left\{\dfrac{f^o(L)}{f(L)}-\dfrac{1-f^o(L)}{1-f(L)}\right\}\omega^o(L),\\
			&\mathbb{E}\left[\dfrac{2Z-1}{f(Z\mid L)}\middle|  L\right]=\dfrac{f^o(L)}{f(L)}-\dfrac{1-f^o(L)}{1-f(L)}.
		\end{align*} 
		Now, we can deduce that
		\begin{align*}
			Q_{53}=&-\mathbb{E}\left[\left\{\left(\dfrac{f^o(L_1)}{f(L_1)}-1\right)\kappa^o(L_1)+\dfrac{f^o(L_1)-f(L_1)}{f(L_1)(1-f(L_1))}\omega^o(L_1)\right\}\dfrac{\gamma(1,L_1)}{\kappa(L_1)}\right]\\
			&+\mathbb{E}\left[\dfrac{f^o(L_1)-f(L_1)}{f(L_1)(1-f(L_1))}\dfrac{\omega(L_1)}{\kappa(L_1)}\gamma(1,L_1)\right]\\
			=&\mathbb{E}\left[\left(1-\dfrac{f^o(L_1)}{f(L_1)}\right)\dfrac{\kappa^o(L_1)}{\kappa(L_1)}
			\{\gamma(1,L_1)-\gamma^o(1,L_1)\}\right]\\
			&-\mathbb{E}\left[\dfrac{f^o(L_1)-f(L_1)}{f(L_1)(1-f(L_1))}
			\dfrac{\gamma(1,L_1)}{\kappa(L_1)}(\omega^o(L_1)-\omega(L_1))\right]\\
			&+\mathbb{E}\left[\left(1-\dfrac{f^o(L_1)}{f(L_1)}\right)\dfrac{\kappa^o(L_1)}{\kappa(L_1)}
			\gamma^o(1,L_1)\right]\\
			=:&Q_{531}+Q_{532}+Q_{533},\\
			Q_{55}=&\mathbb{E}\left[\dfrac{f^o(L_1)-f(L_1)}{f(L_1)(1-f(L_1))}\dfrac{\xi^o(1,L_1)-\xi(1,L_1)}{\kappa(L_1)}\right]\\
			&-\mathbb{E}\left[\dfrac{f^o(L_1)-f(L_1)}{f(L_1)(1-f(L_1))}\dfrac{\xi^o(1,L_1)}{\kappa(L_1)}\right]\\
			=:&Q_{551}+Q_{552}.
		\end{align*}
		Next, recall that
		\begin{align*}
			&\gamma^o(1,L_1)=\mathbb{E}\left[\dfrac{2Z_1-1}{f^o(Z_1\mid L_1)}\dfrac{A_1}{\kappa^o(L_1)}\dfrac{2Z_2-1}{f^o(Z_2\mid L_2)}\dfrac{A_2-1}{\kappa^o(L_2)}h\{Y_1,Y_2\}\middle| L_1\right],\\
			&\gamma^o(2,L_2)=\mathbb{E}\left[\dfrac{2Z_1-1}{f^o(Z_1\mid L_1)}\dfrac{A_1}{\kappa^o(L_1)}\dfrac{2Z_2-1}{f^o(Z_2\mid L_2)}\dfrac{A_2-1}{\kappa^o(L_2)}h\{Y_1,Y_2\}\middle| L_2\right],\\
			&\xi^o(1,L_1)=\mathbb{E}\left[\dfrac{1-Z_1}{1-f^o(L_1)}A_1\dfrac{2Z_2-1}{f^o(Z_2\mid L_2)}\dfrac{A_2-1}{\kappa^o(L_2)}h\{Y_1,Y_2\}\middle| L_1\right],\\
			&\xi^o(2,L_2)=\mathbb{E}\left[\dfrac{2Z_1-1}{f^o(Z_1\mid L_1)}\dfrac{A_1}{\kappa^o(L_1)}\dfrac{1-Z_2}{1-f^o(L_2)}(A_2-1)h\{Y_1,Y_2\}\middle| L_2\right].
		\end{align*}
		We can use these four equalities to get
		\begin{align*}
			&Q_{533}\\*
			=&\mathbb{E}\left[\left(1-\dfrac{f^o(L_1)}{f(L_1)}\right)\dfrac{2Z_1-1}{f^o(Z_1\mid L_1)}\dfrac{A_1}{\kappa(L_1)}
			\dfrac{2Z_2-1}{f^o(Z_2\mid L_2)}\dfrac{A_2-1}{\kappa^o(L_2)}h\{Y_1,Y_2\}\right],\\
			&Q_{552}\\*
			=&-\mathbb{E}\left[\left(\dfrac{f^o(L_1)}{f(L_1)}-\dfrac{1-f^o(L_1)}{1-f(L_1)}\right)
			\dfrac{1-Z_1}{1-f^o(L_1)}\dfrac{A_1}{\kappa(L_1)}
			\dfrac{2Z_2-1}{f^o(Z_2\mid L_2)}\dfrac{A_2-1}{\kappa^o(L_2)}h\{Y_1,Y_2\}\right],\\
			&Q_{533}+Q_{552}\\*
			=&\mathbb{E}\left[\left(1-\dfrac{f^o(Z_1\mid L_1)}{f(Z_1\mid L_1)}\right)\dfrac{2Z_1-1}{f^o(Z_1\mid L_1)}\dfrac{A_1}{\kappa(L_1)}
			\dfrac{2Z_2-1}{f^o(Z_2\mid L_2)}\dfrac{A_2-1}{\kappa^o(L_2)}h\{Y_1,Y_2\}\right],\\
			&Q_{53}+Q_{55}\\*
			=&\mathbb{E}\left[\left(1-\dfrac{f^o(L_1)}{f(L_1)}\right)\dfrac{\kappa^o(L_1)}{\kappa(L_1)}
			\{\gamma(1,L_1)-\gamma^o(1,L_1)\}\right]\\
			&+\mathbb{E}\left[\dfrac{f^o(L_1)-f(L_1)}{f(L_1)(1-f(L_1))}\dfrac{\xi^o(1,L_1)-\xi(1,L_1)}{\kappa(L_1)}\right]\\
			&-\mathbb{E}\left[\dfrac{f^o(L_1)-f(L_1)}{f(L_1)(1-f(L_1))}
			\dfrac{\gamma(1,L_1)}{\kappa(L_1)}(\omega^o(L_1)-\omega(L_1))\right]\\
			&+\mathbb{E}\left[\left(1-\dfrac{f^o(Z_1\mid L_1)}{f(Z_1\mid L_1)}\right)\dfrac{2Z_1-1}{f^o(Z_1\mid L_1)}\dfrac{A_1}{\kappa(L_1)}\dfrac{2Z_2-1}{f^o(Z_2\mid L_2)}\left\{\dfrac{A_2-1}{\kappa^o(L_2)}-\dfrac{A_2-1}{\kappa(L_2)}\right\}h\{Y_1,Y_2\}\right]\\
			&+\mathbb{E}\left[\left(1-\dfrac{f^o(Z_1\mid L_1)}{f(Z_1\mid L_1)}\right)\dfrac{2Z_1-1}{f^o(Z_1\mid L_1)}\dfrac{A_1}{\kappa(L_1)}
			\dfrac{2Z_2-1}{f^o(Z_2\mid L_2)}\dfrac{A_2-1}{\kappa(L_2)}h\{Y_1,Y_2\}\right].
		\end{align*}
		Similarly, we can deduce that
		\begin{align*}
			&Q_{54}+Q_{56}\\=&\mathbb{E}\left[\left(1-\dfrac{f^o(L_2)}{f(L_2)}\right)\dfrac{\kappa^o(L_2)}{\kappa(L_2)}
			\{\gamma(2,L_2)-\gamma^o(2,L_2)\}\right]\\
			&+\mathbb{E}\left[\dfrac{f^o(L_2)-f(L_2)}{f(L_2)(1-f(L_2))}\dfrac{\xi^o(2,L_2)-\xi(2,L_2)}{\kappa(L_2)}\right]\\
			&-\mathbb{E}\left[\dfrac{f^o(L_2)-f(L_2)}{f(L_2)(1-f(L_2))}
			\dfrac{\gamma(2,L_2)}{\kappa(L_2)}(\omega^o(L_2)-\omega(L_2))\right]\\
			&+\mathbb{E}\left[\dfrac{2Z_1-1}{f^o(Z_1\mid L_1)}\left\{\dfrac{A_1}{\kappa^o(L_1)}-\dfrac{A_1}{\kappa(L_1)}\right\}
			\left(1-\dfrac{f^o(Z_2\mid L_2)}{f(Z_2\mid L_2)}\right)\dfrac{2Z_2-1}{f^o(Z_2\mid L_2)}\dfrac{A_2-1}{\kappa(L_2)}h\{Y_1,Y_2\}\right]\\
			&+\mathbb{E}\left[\dfrac{2Z_1-1}{f^o(Z_1\mid L_1)}\dfrac{A_1}{\kappa(L_1)}
			\left(1-\dfrac{f^o(Z_2\mid L_2)}{f(Z_2\mid L_2)}\right)\dfrac{2Z_2-1}{f^o(Z_2\mid L_2)}\dfrac{A_2-1}{\kappa(L_2)}h\{Y_1,Y_2\}\right].
		\end{align*}
		Now we know that
		\begin{align*}
			&\mathbb{E}\left[G_{ov}^{aug}(O_1,O_2;f,\kappa,\omega,\gamma,\xi)-G_{ov}^{aug}(O_1,O_2;f^o,\kappa,\omega,\gamma,\xi)\right]\\
			=&Q_{51}-Q_{52}+Q_{53}+Q_{54}+Q_{55}+Q_{56}\\
			=&\mathbb{E}\left[\left\{\dfrac{2Z_1-1}{f(Z_1\mid  L_1)}-\dfrac{2Z_1-1}{f^o(Z_1\mid  L_1)}\right\}\dfrac{A_1}{\kappa(L_1)}\left\{\dfrac{2Z_2-1}{f(Z_2\mid  L_2)}-\dfrac{2Z_2-1}{f^o(Z_2\mid  L_2)}\right\}\dfrac{A_2-1}{\kappa(L_2)}h\{Y_1,Y_2\}\right]\\
			&+\mathbb{E}\left[\left(1-\dfrac{f^o(L)}{f(L)}\right)\dfrac{\kappa^o(L)}{\kappa(L)}
			\sum_{s=1,2}\{\gamma(s,L)-\gamma^o(s,L)\}\right]\\
			&+\mathbb{E}\left[\dfrac{f^o(L)-f(L)}{f(L)(1-f(L))}\sum_{s=1,2}\dfrac{\xi^o(s,L)-\xi(s,L)}{\kappa(L)}\right]\\
			&-\mathbb{E}\left[\dfrac{f^o(L)-f(L)}{f(L)(1-f(L))}
			\dfrac{\sum_{s=1,2}\gamma(s,L)}{\kappa(L)}(\omega^o(L)-\omega(L))\right]\\
			&+\mathbb{E}\left[\left\{1-\dfrac{f^o(Z_1\mid L_1)}{f(Z_1\mid L_1)}\right\}\dfrac{2Z_1-1}{f^o(Z_1\mid L_1)}\dfrac{A_1}{\kappa(L_1)}\dfrac{2Z_2-1}{f^o(Z_2\mid L_2)}\left\{\dfrac{A_2-1}{\kappa^o(L_2)}-\dfrac{A_2-1}{\kappa(L_2)}\right\}h\{Y_1,Y_2\}\right]\\
			&+\mathbb{E}\left[\dfrac{2Z_1-1}{f^o(Z_1\mid L_1)}\left\{\dfrac{A_1}{\kappa^o(L_1)}-\dfrac{A_1}{\kappa(L_1)}\right\}
			\left\{1-\dfrac{f^o(Z_2\mid L_2)}{f(Z_2\mid L_2)}\right\}\dfrac{2Z_2-1}{f^o(Z_2\mid L_2)}\dfrac{A_2-1}{\kappa(L_2)}h\{Y_1,Y_2\}\right].
		\end{align*}
		Now, combining this equality with Equation~\eqref{exp: 1}, we deduce the result.
		% \end{proof}

	\subsection{Proof of Lemma~\ref{lem: mixed bias property for complier}}
	% \begin{proof}[Proof of Lemma~\ref{lem: mixed bias property for complier}:]
		We directly calculate that
		\begin{align*}
			&\mathbb{E}\left[G_{num}^{aug}(O_1,O_2;\beta)-G_{num}^{aug}(O_1,O_2;\beta^o)\right]\\
			=&\mathbb{E}\left[\dfrac{(2Z_1-1)A_1}{f(Z_1\mid L_1)}\dfrac{(2Z_2-1)(A_2-1)}{f(Z_2\mid L_2)}h\{Y_1,Y_2\}\right]-\mathbb{E}\left[G_{num}^{aug}(O_1,O_2;\beta^o)\right]\\
			&+\mathbb{E}\left[\left(1-\dfrac{f^o(L_1)}{f(L_1)}\right)\mu(1,1,L_1)-\left(1-\dfrac{1-f^o(L_1)}{1-f(L_1)}\right)\mu(1,0,L_1)\right]\\
			&+\mathbb{E}\left[\left(1-\dfrac{f^o(L_2)}{f(L_2)}\right)\mu(2,1,L_2)-\left(1-\dfrac{1-f^o(L_2)}{1-f(L_2)}\right)\mu(2,0,L_2)\right]\\
			=&\mathbb{E}\left[\dfrac{(2Z_1-1)A_1}{f(Z_1\mid L_1)}\dfrac{(2Z_2-1)(A_2-1)}{f(Z_2\mid L_2)}h\{Y_1,Y_2\}\right]-\mathbb{E}\left[G_{num}^{aug}(O_1,O_2;\beta^o)\right]\\
			&+\mathbb{E}\left[\left(1-\dfrac{f^o(L_1)}{f(L_1)}\right)\mu^o(1,1,L_1)-\left(1-\dfrac{1-f^o(L_1)}{1-f(L_1)}\right)\mu^o(1,0,L_1)\right]\\
			&+\mathbb{E}\left[\left(1-\dfrac{f^o(L_2)}{f(L_2)}\right)\mu^o(2,1,L_2)-\left(1-\dfrac{1-f^o(L_2)}{1-f(L_2)}\right)\mu^o(2,0,L_2)\right]\\
			&+\mathbb{E}\left[\begin{array}{l}
				\left(1-\dfrac{f^o(L_1)}{f(L_1)}\right)\{\mu(1,1,L_1)-\mu^o(1,1,L_1)\}\\
				-\left(1-\dfrac{1-f^o(L_1)}{1-f(L_1)}\right)\{\mu(1,0,L_1)-\mu^o(1,0,L_1)\}
			\end{array}\right]\\
			&+\mathbb{E}\left[\begin{array}{l}
				\left(1-\dfrac{f^o(L_2)}{f(L_2)}\right)\{\mu(2,1,L_2)-\mu^o(2,1,L_2)\}\\
				-\left(1-\dfrac{1-f^o(L_2)}{1-f(L_2)}\right)\{\mu(2,0,L_2)-\mu^o(2,0,L_2)\}
			\end{array}\right]\\
			=:&Q_{61}+Q_{62}+Q_{63}+Q_{64}+Q_{65}.
		\end{align*}
		We calculate the first three terms as
		\begin{align*}
			&Q_{61}+Q_{62}+Q_{63}\\=&\mathbb{E}\left[\dfrac{(2Z_1-1)A_1}{f(Z_1\mid L_1)}\dfrac{(2Z_2-1)(A_2-1)}{f(Z_2\mid L_2)}h\{Y_1,Y_2\}\right]-\mathbb{E}\left[G_{num}^{aug}(O_1,O_2;\beta^o)\right]\\
			&+\mathbb{E}\left[\begin{array}{l}
				\left(1-\dfrac{f^o(L_1)}{f(L_1)}\right)\mathbb{E}\left[\dfrac{Z_1}{f^o(L_1)}A_1\dfrac{2Z_2-1}{f^o(Z_2\mid L_2)}(A_2-1)h\{Y_1,Y_2\}\middle| L_1\right]\\
				-\left(1-\dfrac{1-f^o(L_1)}{1-f(L_1)}\right)\mathbb{E}\left[\dfrac{1-Z_1}{1-f^o(L_1)}A_1\dfrac{2Z_2-1}{f^o(Z_2\mid L_2)}(A_2-1)h\{Y_1,Y_2\}\middle| L_1\right]
			\end{array}\right]\\
			&+\mathbb{E}\left[\begin{array}{l}
				\left(1-\dfrac{f^o(L_2)}{f(L_2)}\right)\mathbb{E}\left[\dfrac{Z_2}{f^o(L_2)}A_1\dfrac{2Z_1-1}{f^o(Z_1\mid L_1)}(A_2-1)h\{Y_1,Y_2\}\middle| L_2\right]\\
				-\left(1-\dfrac{1-f^o(L_2)}{1-f(L_2)}\right)\mathbb{E}\left[\dfrac{1-Z_2}{1-f^o(L_2)}A_1\dfrac{2Z_1-1}{f^o(Z_1\mid L_1)}(A_2-1)h\{Y_1,Y_2\}\middle| L_2\right]
			\end{array}\right]\\
			=&\mathbb{E}\left[\dfrac{(2Z_1-1)A_1}{f(Z_1\mid L_1)}\dfrac{(2Z_2-1)(A_2-1)}{f(Z_2\mid L_2)}h\{Y_1,Y_2\}\right]-\mathbb{E}\left[G_{num}^{aug}(O_1,O_2;\beta^o)\right]\\
			&+\mathbb{E}\left[\begin{array}{l}
				\left(1-\dfrac{f^o(L_1)}{f(L_1)}\right)\dfrac{Z_1}{f^o(L_1)}A_1\dfrac{2Z_2-1}{f^o(Z_2\mid L_2)}(A_2-1)h\{Y_1,Y_2\}\\
				-\left(1-\dfrac{1-f^o(L_1)}{1-f(L_1)}\right)\dfrac{1-Z_1}{1-f^o(L_1)}A_1\dfrac{2Z_2-1}{f^o(Z_2\mid L_2)}(A_2-1)h\{Y_1,Y_2\}
			\end{array}\right]\\
			&+\mathbb{E}\left[\begin{array}{l}
				\left(1-\dfrac{f^o(L_2)}{f(L_2)}\right)\dfrac{Z_2}{f^o(L_2)}A_1\dfrac{2Z_1-1}{f^o(Z_1\mid L_1)}(A_2-1)h\{Y_1,Y_2\}\\
				-\left(1-\dfrac{1-f^o(L_2)}{1-f(L_2)}\right)\dfrac{1-Z_2}{1-f^o(L_2)}A_1\dfrac{2Z_1-1}{f^o(Z_1\mid L_1)}(A_2-1)h\{Y_1,Y_2\}
			\end{array}\right]\\
			=&\mathbb{E}\left[\dfrac{(2Z_1-1)A_1}{f(Z_1\mid L_1)}\dfrac{(2Z_2-1)(A_2-1)}{f(Z_2\mid L_2)}h\{Y_1,Y_2\}\right]-\mathbb{E}\left[G_{num}^{aug}(O_1,O_2;\beta^o)\right]\\
			&+\mathbb{E}\left[
			%		\left\{\begin{array}{l}
				\left(\dfrac{2Z_1-1}{f^o(Z_1\mid L_1)}-\dfrac{2Z_1-1}{f(Z_1\mid L_1)}\right)A_1\dfrac{2Z_2-1}{f^o(Z_2\mid L_2)}(A_2-1)h\{Y_1,Y_2\}
				%		\end{array}\right\}
			\right]\\
			&+\mathbb{E}\left[
			%		\left\{\begin{array}{l}
				\dfrac{2Z_1-1}{f^o(Z_1\mid L_1)}A_1\left(\dfrac{2Z_2-1}{f^o(Z_2\mid L_2)}-\dfrac{2Z_2-1}{f(Z_2\mid L_2)}\right)(A_2-1)h\{Y_1,Y_2\}
				%		\end{array}\right\}
			\right]\\
			=&\mathbb{E}\left[\left\{\dfrac{2Z_1-1}{f(Z_1\mid L_1)}-\dfrac{2Z_1-1}{f^o(Z_1\mid L_1)}\right\}A_1\left\{\dfrac{2Z_2-1}{f(Z_2\mid L_2)}-\dfrac{2Z_2-1}{f^o(Z_2\mid L_2)}\right\}(A_2-1)h\{Y_1,Y_2\}\right].
			%			&+\mathbb{E}\left[
			%			\dfrac{2Z_1-1}{f^o(Z_1\mid L_1)}A_1\dfrac{2Z_2-1}{f^o(Z_2\mid L_2)}(A_2-1)h\{Y_1,Y_2\}
			%			\right]-\mathbb{E}\left[G_{num}^{aug}(O_1,O_2;\beta^o)\right].
		\end{align*}
		In summary, we can deduce that
		\begin{align*}
			&\mathbb{E}\left[G_{num}^{aug}(O_1,O_2;\beta)-G_{num}^{aug}(O_1,O_2;\beta^o)\right]\\
			=&\mathbb{E}\left[\left\{\dfrac{2Z_1-1}{f(Z_1\mid L_1)}-\dfrac{2Z_1-1}{f^o(Z_1\mid L_1)}\right\}A_1\left\{\dfrac{2Z_2-1}{f(Z_2\mid L_2)}-\dfrac{2Z_2-1}{f^o(Z_2\mid L_2)}\right\}(A_2-1)h\{Y_1,Y_2\}\right]\\
			&+\mathbb{E}\left[\begin{array}{l}
				\left(1-\dfrac{f^o(L_1)}{f(L_1)}\right)\{\mu(1,1,L_1)-\mu^o(1,1,L_1)\}\\
				-\left(1-\dfrac{1-f^o(L_1)}{1-f(L_1)}\right)\{\mu(1,0,L_1)-\mu^o(1,0,L_1)\}
			\end{array}\right]\\
			&+\mathbb{E}\left[\begin{array}{l}
				\left(1-\dfrac{f^o(L_2)}{f(L_2)}\right)\{\mu(2,1,L_2)-\mu^o(2,1,L_2)\}\\
				-\left(1-\dfrac{1-f^o(L_2)}{1-f(L_2)}\right)\{\mu(2,0,L_2)-\mu^o(2,0,L_2)\}
			\end{array}\right].
		\end{align*}
		This finishes the proof of Equation~\eqref{eq: mixed bias num}.
		On the other hand,
		\begin{align*}
			&\mathbb{E}\left[G_{den}^{aug}(O;\beta)-G_{den}^{aug}(O;\beta^o)\right]\\
			=&\mathbb{E}\left[\left(1-\dfrac{f^o(L)}{f(L)}\right)\pi(1,L)-\left(1-\dfrac{1-f^o(L)}{1-f(L)}\right)\pi(0,L)\right]\\
			&+\mathbb{E}[\left(\dfrac{Z}{f(L)}-\dfrac{1-Z}{1-f(L)}\right)A]-\mathbb{E}\left[G_{den}^{aug}(O;\beta^o)\right]\\
			=&\mathbb{E}\left[\left(1-\dfrac{f^o(L)}{f(L)}\right)\pi(1,L)-\left(1-\dfrac{1-f^o(L)}{1-f(L)}\right)\pi(0,L)\right]\\
			&+\mathbb{E}\left[\dfrac{f^o(L)}{f(L)}\pi^o(1,L)-\dfrac{1-f^o(L)}{1-f(L)}\pi^o(0,L)\right]-\mathbb{E}\left[G_{den}^{aug}(O;\beta^o)\right]\\
			=&\mathbb{E}\left[\left(1-\dfrac{f^o(L)}{f(L)}\right)\{\pi(1,L)-\pi^o(1,L)\}-\left(1-\dfrac{1-f^o(L)}{1-f(L)}\right)\{\pi(0,L)-\pi^o(0,L)\}\right]\\
			&+\mathbb{E}[\pi^o(1,L)-\pi^o(0,L)]-\mathbb{E}\left[G_{den}^{aug}(O;\beta^o)\right]\\
			=&\mathbb{E}\left[\left(1-\dfrac{f^o(L)}{f(L)}\right)\{\pi(1,L)-\pi^o(1,L)\}-\left(1-\dfrac{1-f^o(L)}{1-f(L)}\right)\{\pi(0,L)-\pi^o(0,L)\}\right].
		\end{align*}
		This finishes the proof of Equation~\eqref{eq: mixed bias den}.

		{\setlength{\baselineskip}{1\baselineskip}
			\putbib[reference]
		}
	\end{bibunit}

\end{document}